\documentclass[a4paper,fleqn]{cas-sc}
\usepackage[authoryear,round]{natbib}
\usepackage{amsmath,amssymb,booktabs,tabularx,array,multirow,makecell}
\usepackage{tabularray}

\usepackage{xcolor}
\usepackage{placeins}
\usepackage{ragged2e}
\usepackage{microtype}
\usepackage{xurl}
\ExplSyntaxOn
\cs_new_eq:NN \wl_original_printorcid: \printorcid
\RenewDocumentCommand \printorcid {} { \seq_if_empty:NF \g_stm_orcid_seq { \wl_original_printorcid: } }
\cs_set:Npn \__first_footerline: {}
\ExplSyntaxOff
\begin{document}
\let\WriteBookmarks\relax
\shorttitle{}
\shortauthors{Y. Yan et al.}
\title[mode=title]{SmartPNT-WLR: A Diverse-Scenario Multisensor Dataset for Wheel-Legged Robots and a Robust LIVO Framework Incorporating Leg-Kinematic and Wheel-Speed Constraints}
\author[1,2]{Yanlai Yan}
\author[1]{Feng Zhu}
\cormark[1]
\ead{fzhu@whu.edu.cn}
\author[1]{Jiarui Lv}
\author[1]{Haitao Yu}
\author[1]{Zhichao Tian}
\author[1]{Kaihong Chen}
\author[1,2]{Xiaohong Zhang}
\affiliation[1]{organization={School of Geodesy and Geomatics, Wuhan University},
                city={Wuhan}, postcode={430079}, country={China}}
\affiliation[2]{organization={Chinese Antarctic Center of Surveying and Mapping, Wuhan University},
                city={Wuhan}, state={Hubei}, postcode={430079}, country={China}}
\cortext[1]{Corresponding author.}
\begin{abstract}
Wheel-legged survey robots can roll along paved roads and step across obstacles or between floors. Mapping these environments requires a continuous sensor trajectory through changes in wheel contact and shocks at touchdown. We introduce SmartPNT-WLR, a multisensor dataset comprising 17 mixed-terrain surveys with 12.54\,km of reference trajectories. A MID-360 LiDAR, two fisheye cameras, two onboard 96-channel LiDARs and IMUs record the scene and platform motion alongside measurements from all 12 leg joints and four driven wheels. Raw rover and base-station GNSS observations and separate handheld laser surveys support georeferencing and map-based localization. We evaluate against 200\,Hz POSMind reference trajectories. POSMind applies bidirectional smoothing to tightly coupled GNSS/SINS outdoors and to loosely coupled scan-to-map positions and HG4930 IMU measurements indoors. Benchmarking FAST-LIVO2 revealed displacement errors after touchdown and vertical drift on a multilevel route. To constrain motion through these transitions, we developed WLR-LIVO, which estimates the MID-360 IMU velocity from loaded wheels. Supported velocities before and after a clipped landing recover the missing velocity increment. During rolling and stepping, the same contact model supplies directional velocity observations or bounds the predicted three-dimensional velocity. In real-time runs, WLR-LIVO reduced route-mean aligned position RMSE by 71.5\% relative to FAST-LIVO2, with lower error on 11 of the 17 routes.
\end{abstract}
\maketitle
\hypersetup{pdfauthor={Yanlai Yan, Feng Zhu, Jiarui Lv, Haitao Yu, Zhichao Tian, Kaihong Chen, Xiaohong Zhang},pdftitle={SmartPNT-WLR: A Diverse-Scenario Multisensor Dataset for Wheel-Legged Robots and a Robust LIVO Framework Incorporating Leg-Kinematic and Wheel-Speed Constraints},pdfsubject={Multisensor dataset and robust localization for wheel-legged robots}}
\section{Introduction}
A wheeled survey vehicle can cover an avenue efficiently and still be stopped by the first flight of stairs at its destination. A conventional quadruped can negotiate the stairs and choose footholds on broken ground, but must cycle its legs throughout the long, level approach. For inspection, autonomous surveying and mobile mapping, both parts of the journey matter. Corridors link stairwells, paved roads lead onto grass, and a survey may extend into a parking structure beyond satellite coverage. Putting a driven wheel at the end of each leg allows one carrier to roll over sustained level sections and step across obstacles with the same instruments on its back. In experiments on ANYmal equipped with wheels, \citet{bjelonic} reported a 4\,m/s driving speed and an 83\% lower cost of transport than trotting in their comparison. Kilometre-scale autonomous missions in Zurich and Seville have demonstrated the practicality of this form of mobility \citep{leehybrid}. Realizing its surveying potential requires a reliable trajectory for the instruments throughout the change in locomotion.

During a stair descent, the front wheels can reach the lower surface while the rear wheels still support the chassis above. A rotating wheel may advance the robot, turn as a loaded leg retracts, or spin freely. The encoder records wheel rotation in all three cases. Interpreting that rotation requires the motion of the wheel hub and evidence of ground contact. A sudden landing can also clip the accelerometer on the mapping payload. Wheel speed times wheel radius then gives an incomplete description of chassis motion, and integrating the recorded acceleration can miss part of the velocity change. Even if good scan geometry returns at the next landing, the height error acquired during descent can carry into the survey of the next floor. This relationship between platform motion and the placement of subsequent observations is central to kinematic laser scanning \citep{poeppl}.

Few field datasets record the wheel, leg and mapping-sensor measurements together over such transitions. Raw satellite observations on an instrumented road vehicle can support a comparison of GNSS and inertial processing under different sky views \citep{great,smart}. They cannot reveal which of four articulated wheels is carrying load. Legged field collections capture the kinematics of uneven terrain and the loss of support during stepping \citep{grandtour,zhao}. A driven wheel adds an independent rotation at each end effector. An odometry experiment on such a carrier needs both kinds of motor measurement, synchronized with the inertial record and the survey payload. A mapping experiment also needs an independently acquired description of the scene against which a reconstruction or localization result can be checked.

\begin{figure}[pos=tbp]
\centering
\includegraphics[width=0.98\linewidth]{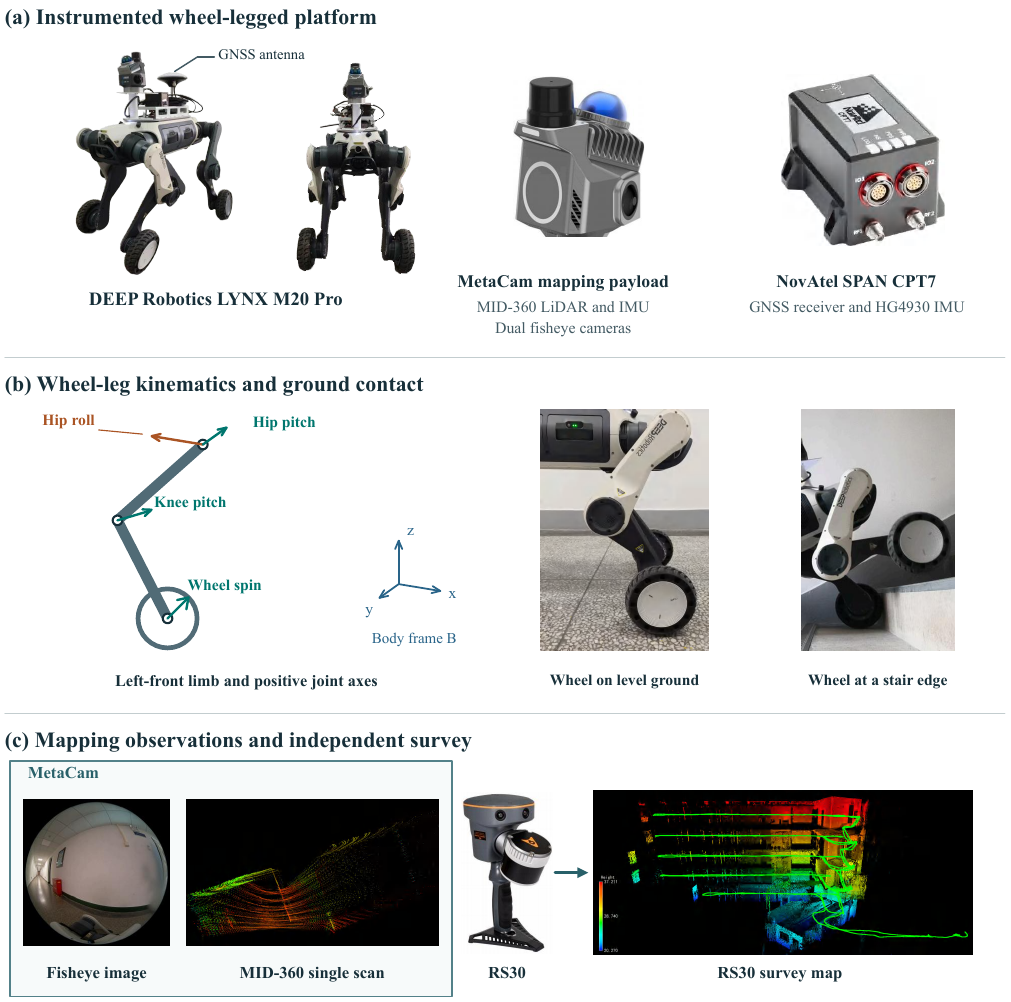}
\caption{SmartPNT-WLR survey platform and measurements. (a) LYNX M20 Pro, MetaCam and CPT7 GNSS/SINS system. (b) Positive axes of the left-front wheel--leg assembly, with the chassis frame pointing forward ($x$), left ($y$) and up ($z$), and photographs of wheel contact on level ground and at a stair edge. (c) MetaCam image and MID-360 scan alongside a separately acquired RS30 map.}
\label{fig:survey-rig}
\end{figure}

SmartPNT-WLR comprises 17 surveys with a DEEP Robotics LYNX M20 Pro (Fig.~\ref{fig:survey-rig}). The same platform carries a MID-360 LiDAR and fisheye cameras, front and rear 96-channel LiDARs, IMUs, a navigation receiver and encoders on all twelve leg joints and four wheel motors. The archive also includes raw GNSS measurements from the rover and the survey-day base station. Each route has an accompanying CHCNAV RS30 handheld survey. Researchers can combine raw rover and base measurements with inertial observations for precise positioning and attitude determination, then study the transition to LiDAR or visual navigation as the robot moves indoors. Recorded joint angles, rates and efforts also allow a step seen in the scanner trajectory to be traced to the motion of individual limbs. We document how the reference trajectory was obtained for each environment.

Route-wise evaluation of FAST-LIVO2 exposed two practically important error patterns. On Square 02, the estimator continued to output poses through repeated touchdown impacts, yet its displacement error rose sharply. On Building 01, repeated stair transitions were accompanied by substantial vertical drift. The synchronized IMU, wheel and leg records let us examine these errors against accelerometer clipping, wheel rotation and changes in support. Together, the observations point to a shared modelling gap: wheel rotation does not by itself specify chassis motion. The wheel hub also moves with the articulated leg, and a rotating wheel provides no ground-motion measurement when it is unloaded. At touchdown, clipping can additionally remove part of the inertial velocity increment.

We address these cases with WLR-LIVO, a wheel-leg-informed extension of FAST-LIVO2 that expresses each wheel observation as a constraint on the velocity of the same MID-360 IMU state. Wheel rotation, leg kinematics and load-related motor effort determine whether an observation supplies a directional velocity measurement, bounds the admissible velocity during stepping, or provides a supported velocity before or after an impact. The same wheel--ground contact model provides all three constraints, which are incorporated into the FAST-LIVO2 trajectory alongside its LiDAR and visual updates. We evaluate the resulting position estimates on all 17 routes. The WLR-LIVO implementation and the dataset are released through the project website.

The contributions are as follows.
\begin{enumerate}
\item SmartPNT-WLR couples complete wheel--leg motor telemetry with laser, visual, inertial and raw GNSS measurements, base-station files and a handheld survey of every route. The 17 benchmark routes cover 12.54\,km of sampled reference track. The inventory specifies the signals available to satellite, robot-state and map-based methods.
\item A contact-constrained odometry formulation uses wheel and leg motion at the physical point whose trajectory is required for mapping. It relates observations across an impact and within a rolling or stepping interval to the same velocity state. It requires neither a loop closure nor an external navigation solution during odometry.
\item A route-by-route benchmark compares visual, LiDAR and contact-aided estimators on the same surveys. In the paired benchmark, 11 of 17 routes improve and the route mean falls from 5.796 to 1.651\,m. We examine how the change in route ATE relates to velocity errors at touchdown and to height transfer between floors.
\end{enumerate}

\section{Related work}
\subsection{Sensor measurements and reference surveys in mobile mapping datasets}
\label{sec:data-literature}

A wheel encoder measures the rotation of a wheel. On a survey vehicle, that rotation can be converted to distance while the tyre rolls without slipping. NCLT provides separate left and right wheel velocities, Boreas includes pulses from a vehicle wheel encoder, and i2Nav-Robot records the speed and steering angle of each of four wheels \citep{dsNclt,dsBoreas,tang}. On a wheel-legged robot, an encoder also registers rotation while the wheel is airborne. Interpreting those readings requires measurements from the leg carrying that wheel. FusionPortableV2 illustrates the distinction. The A1 sequences include the angle, angular velocity and estimated torque of each leg joint, whereas the wheel encoders belong to a different vehicle \citep{dsFusion}. GrandTour records all twelve leg actuators on an ANYmal-D, and QuadSLAM pairs leg kinematics with prism tracking over stairs and uneven ground \citep{grandtour,zhao}. On wheel-legged platforms, the Go2-W acquisition of \citet{en3d} records leg and wheel measurements across four environments. \citet{wei} use the efforts of sixteen actuators, leg kinematics and wheel speeds in experiments with slip and weak LiDAR geometry.

Table~\ref{tab:data-comparison} compares the available sensor measurements, site surveys and trajectory references across platform types. It distinguishes published trajectories from the raw GNSS observations used to compute them. KITTI distributes an OXTS navigation solution, and HeLiPR gives reference poses at the acquisition times of four different laser scanners \citep{dsKitti,dsHelipr}. UrbanNav, M2DGR, GREAT and SmartPNT-MSF supply satellite code and carrier-phase measurements that permit users to recompute a rover trajectory \citep{dsUrbanNav,dsM2dgr,great,smart}. SmartPNT-MSF explicitly includes the corresponding base-station observation files. For independent checks of scene geometry, Newer College and Hilti--Oxford provide terrestrial laser scans, GEODE provides surveyed stair maps, and the CERBERUS finals provide the organizer's survey of the underground course \citep{dsNewer,dsHilti,dsGeode,dsCerberus}. In DiTer, the published map accumulates returns along the robot's own LiDAR--inertial trajectory \citep{dsDiter}.

\newcommand{\wlDataYes}{\ensuremath{\checkmark}}
\newcommand{\wlDataNo}{\ensuremath{\times}}
\newcommand{\wlDataNA}{\textendash}
\newcommand{\wlDataHead}[2]{\makecell[l]{#1\\#2}}
\begin{table*}[pos=tbp]
\centering
\caption{Sensor measurements, site surveys and reference trajectories in SmartPNT-WLR and 17 public datasets.}
\label{tab:data-comparison}
\footnotesize
\begin{tblr}{
  width=\linewidth,
  colspec={Q[wd=.118\linewidth] Q[wd=.167\linewidth] *{9}{l} X},
  cells={halign=l,valign=m}, colsep=1.65pt, rowsep=.8pt,
  column{1}={leftsep=0pt}, column{12}={rightsep=0pt},
  row{1,2}={rowsep=1.4pt},
  hline{1,Z}={.7pt}, hline{3,12,15,20}={.45pt}, hline{2}={3-10}{.3pt}
}
\SetCell[r=2]{l} Platform & \SetCell[r=2]{l} Collection &
\SetCell[c=3]{l} Mapping sensors & & &
\SetCell[c=3]{l} Proprioception & & &
\SetCell[c=2]{l} Raw GNSS & &
\SetCell[r=2]{l} \wlDataHead{Site}{scan} & \SetCell[r=2]{l} Setting and trajectory reference\\
 & & LiDAR & Image & IMU & \wlDataHead{Leg}{joint} & \wlDataHead{Wheel}{encoder} & \wlDataHead{Motor}{effort} & Rover & Base & & \\
\SetCell[r=9]{l} \emph{Road vehicles and wheeled ground robots} & KITTI raw \citeyearpar{dsKitti} & \wlDataYes & \wlDataYes & \wlDataYes & \wlDataNA & \wlDataNo & \wlDataNA & \wlDataNo & \wlDataNo & \wlDataNo & Road scenes. OXTS navigation.\\
 & NCLT \citeyearpar{dsNclt} & \wlDataYes & \wlDataYes & \wlDataYes & \wlDataNA & \wlDataYes & \wlDataNA & \wlDataNo & \wlDataNo & \wlDataNo & Campus. SLAM graph and odometry.\\
 & Boreas \citeyearpar{dsBoreas} & \wlDataYes & \wlDataYes & \wlDataYes & \wlDataNA & \wlDataYes & \wlDataNA & \wlDataNo & \wlDataNo & \wlDataNo & Multi-season roads. GNSS/SINS and wheel encoder.\\
 & UrbanNav \citeyearpar{dsUrbanNav} & \wlDataYes & \wlDataYes & \wlDataYes & \wlDataNA & \wlDataNo & \wlDataNA & \wlDataYes & \wlDataYes & \wlDataNo & Street canyons. Integrated navigation.\\
 & HeLiPR \citeyearpar{dsHelipr} & \wlDataYes & \wlDataNo & \wlDataYes & \wlDataNA & \wlDataNo & \wlDataNA & \wlDataNo & \wlDataNo & \wlDataNo & Roads and campus. Per-LiDAR navigation poses.\\
 & M2DGR \citeyearpar{dsM2dgr} & \wlDataYes & \wlDataYes & \wlDataYes & \wlDataNA & \wlDataNo & \wlDataNA & \wlDataYes & \wlDataNo & \wlDataNo & Streets, rooms, lifts. RTK/SINS, prism or motion capture.\\
 & GREAT \citeyearpar{great} & \wlDataYes & \wlDataYes & \wlDataYes & \wlDataNA & \wlDataNo & \wlDataNA & \wlDataYes & \wlDataNo & \wlDataNo & Campus and roads. GNSS/SINS. Campus rover files are public.\\
 & SmartPNT-MSF \citeyearpar{smart} & \wlDataYes & \wlDataYes & \wlDataYes & \wlDataNA & \wlDataNo & \wlDataNA & \wlDataYes & \wlDataYes & \wlDataNo & Campus and roads. GNSS/SINS.\\
 & i2Nav-Robot \citeyearpar{tang} & \wlDataYes & \wlDataYes & \wlDataYes & \wlDataNA & \wlDataYes & \wlDataNA & \wlDataNo & \wlDataNo & \wlDataNo & Indoor and outdoor. GNSS/SINS or map-aided INS.\\
\SetCell[r=3]{l} \emph{Handheld and mixed survey platforms} & Newer College \citeyearpar{dsNewer} & \wlDataYes & \wlDataYes & \wlDataYes & \wlDataNA & \wlDataNA & \wlDataNA & \wlDataNo & \wlDataNo & \wlDataYes & Buildings and parkland. Registration to BLK360 scans.\\
 & Hilti--Oxford 2022 \citeyearpar{dsHilti} & \wlDataYes & \wlDataYes & \wlDataYes & \wlDataNA & \wlDataNA & \wlDataNA & \wlDataNo & \wlDataNo & \wlDataYes & Building site and theatre. Surveyed control and selected dense tracks.\\
 & GEODE \citeyearpar{dsGeode} & \wlDataYes & \wlDataYes & \wlDataYes & \wlDataNA & \wlDataNo & \wlDataNA & \wlDataNo & \wlDataNo & \wlDataYes & Tunnels, stairs, roads, waterways. GNSS/SINS, prism or motion capture.\\
\SetCell[r=5]{l} \emph{Walking quadrupeds} & CERBERUS finals \citeyearpar{dsCerberus} & \wlDataYes & \wlDataYes & \wlDataYes & \wlDataNo & \wlDataNA & \wlDataNo & \wlDataNo & \wlDataNo & \wlDataYes & Underground. Registration to the competition survey.\\
 & DiTer \citeyearpar{dsDiter} & \wlDataYes & \wlDataYes & \wlDataYes & \wlDataNo & \wlDataNA & \wlDataNo & \wlDataNo & \wlDataNo & \wlDataNo & Sand, vegetation and slopes. LiDAR--inertial SLAM.\\
 & FusionPortableV2 A1 \citeyearpar{dsFusion} & \wlDataYes & \wlDataYes & \wlDataYes & \wlDataYes & \wlDataNA & L & \wlDataNo & \wlDataNo & \wlDataYes & Grass and garage. Prism tracking on grass.\\
 & GrandTour \citeyearpar{grandtour} & \wlDataYes & \wlDataYes & \wlDataYes & \wlDataYes & \wlDataNA & L & \wlDataNo & \wlDataNo & \wlDataNo & Buildings, city, Alps. GNSS/SINS, prism or fused trajectory.\\
 & QuadSLAM \citeyearpar{zhao} & \wlDataYes & \wlDataNo & \wlDataYes & \wlDataYes & \wlDataNA & L & \wlDataNo & \wlDataNo & \wlDataNo & Campus and stairs. TS60 prism tracking.\\
\emph{Wheel-legged quadrupeds} & \textbf{SmartPNT-WLR} & \wlDataYes & \wlDataYes & \wlDataYes & \wlDataYes & \wlDataYes & LW & \wlDataYes & \wlDataYes & \wlDataYes & Roads, slopes, woodland, garages and stairs. GNSS/SINS or map-aided INS.\\
\end{tblr}
\par\smallskip
\begin{minipage}{\linewidth}\footnotesize
\wlDataYes{} = supplied for at least one sequence, \wlDataNo{} = not provided in the named public release, \wlDataNA{} = inapplicable to the carrier. Wheel encoder denotes individual wheel rotation. Effort covers all leg motors (L) or all leg and wheel motors (LW). Raw GNSS denotes per-satellite code and carrier phase. A site scan is a separately surveyed scene.
\end{minipage}
\end{table*}

SmartPNT-WLR comprises 17 routes recorded with a LYNX M20 Pro. Its mapping payload records a Livox MID-360, its IMU and two fisheye cameras. The robot records front and rear 96-channel LiDARs, both scanner IMUs, a body IMU, and the position, speed and effort of twelve leg motors and four wheel motors. The archive includes raw rover GNSS observations from MetaCam and a NovAtel SPAN CPT7, base-station observations and ephemerides, and position and attitude solutions from the CPT7 and its HG4930 IMU. The rover and base observations and the HG4930 inertial measurements allow users to recompute high-precision position and attitude with their own GNSS/SINS processing. The evaluation uses 200\,Hz POSMind reference trajectories derived from GNSS/SINS outdoors and from map-aided inertial processing indoors. An operator independently surveyed each route with a CHCNAV RS30. The per-route map product for release is a georeferenced LAS point cloud of the same environment.

\subsection{From vehicle wheel odometry to articulated contact}
A rolling constraint is often written for a velocity in the horizontal plane of a rigid vehicle. The wheel radius relates spin to longitudinal motion and a lateral constraint reflects the alignment of the axle. These relationships become uncertain on deformable terrain or during slip. \citet{okawara} adapt a kinematic wheel model online in a LiDAR--IMU--wheel factor graph. On a wheel-legged platform, hub motion adds a separate term even under perfect traction. During leg retraction the hub can rise relative to the chassis while the rim remains supported. Treating the hub as rigidly attached to the chassis would attribute this vertical motion to the survey instruments.

For a walking quadruped, a planted foot provides a motion reference between steps. Pronto fuses joint kinematics with inertial and exteroceptive observations in an extended Kalman filter \citep{pronto}. Leg-KILO combines kinematic, inertial and LiDAR measurements on dynamic legged robots \citep{legkilo}. Both have publicly accessible implementations. VILENS integrates this information with imagery, LiDAR and inertial measurements in a factor graph \citep{vilens}. \citet{zhao} relate per-leg consistency and locomotion state to the reliability of contact-aided mapping in complex terrain. Their separation of disturbed-motion intervals from ordinary traverses is especially relevant to a scanner carried above articulated legs. A wheel in sustained contact brings a different geometrical condition: as it rotates, successive rim material points occupy the contact location. Holding a fixed foot point in the world over an entire support interval would introduce a bias even on level pavement.

Hybrid driving and stepping estimators explicitly account for wheel geometry and contact motion \citep{hosseini}. \citet{sun} infer reliable kinematic anchors from motor and IMU measurements for both legged and wheel-legged robots. \citet{wei} use proprioceptive history to learn directional wheel-motion uncertainty and adjust how a LiDAR--inertial estimator uses information in geometrically weak directions. These studies establish the value of contact and the risk of accepting a slipping wheel. At touchdown, another source of odometry error is accelerometer saturation. Two trustworthy velocities that bracket a clipped landing constrain the time integral of missing specific force. During a step, several wheels can bound a three-dimensional velocity even when none can supply a precise continuous measurement. Both uses depend on load, articulation and wheel rotation at the time of observation.

\subsection{Visual and LiDAR odometry for mobile mapping}
Visual--inertial odometry estimates motion by following image features across frames and integrating IMU measurements between exposures. VINS-Mono optimizes a sliding window of recent states, whereas OpenVINS uses a filter to update the inertial state from feature tracks \citep{qin,geneva}. ORB-SLAM3 also supports visual--inertial estimation and can recognize previously mapped places to close loops or merge maps \citep{orbslamthree}. On a multi-storey survey, such a revisit can constrain accumulated drift long after the robot has crossed a staircase.

LiDAR provides complementary observations on blank walls and in poorly lit corridors. FAST-LIO2 registers individual scan points against an incremental local map. Point-LIO updates the state as each range measurement arrives, increasing the temporal resolution available for rapid motion \citep{xu,pointlio}. LIO-SAM uses a factor graph to combine inertial increments with LiDAR odometry and can incorporate loop closures or satellite positions when available \citep{liosam}. These systems rely on the distribution of visible surfaces: successive scans of a long, straight corridor can constrain distance to its walls more strongly than translation along them.

LVI-SAM couples visual--inertial and LiDAR--inertial estimation, while R3LIVE and FAST-LIVO2 exploit image intensities alongside range data in a shared map \citep{lvisam,r3live,zheng}. An image or scan describes motion through a change in the observed scene. Loaded wheels provide a measurement of motion at the robot itself, including during the interval between those observations. This motivates the use of wheel and leg kinematics within FAST-LIVO2 when the platform rolls onto uneven ground or descends a stair.

\section{SmartPNT-WLR}
\label{sec:dataset}

\subsection{One survey, three measurement systems}
The LYNX M20 Pro (DEEP Robotics, Fig.~\ref{fig:survey-rig}) carried the mapping instruments along 17 routes in July 2026. Each leg has two hip axes, a knee and a driven wheel. The encoders therefore record 16 motor states even when the robot translates almost entirely by rolling. A rigidly mounted MetaCam observes the surroundings through a Livox MID-360 and two fisheye cameras. Its IMU measures the motion of the mapping payload. The robot also has two 96-channel laser scanners, one facing forward and one rearward, their respective IMUs, and a body IMU. These measurements distinguish three motions that can look alike in a wheel encoder trace. An encoder responds to a wheel carrying the chassis along a road, a wheel moving with a swinging leg, and a wheel spinning as the body drops to the next step. The leg configuration, motor effort and payload acceleration help interpret what that change means for the mapping trajectory.

A NovAtel SPAN CPT7 records the rover's satellite observations and inertial navigation data. Its OEM7 receiver is integrated with a Honeywell HG4930, a tactical-grade MEMS IMU. All routes were recorded with the HG4930-AN04 configured at 100\,Hz \citep{novatelcpt7,novatelhg4930}. A surveyor scanned all 17 route environments separately with a CHCNAV RS30. The map format for all routes is a georeferenced LAS point cloud, which allows robot scans from a traverse to be registered against an independently measured scene.

\subsection{Sensor streams and survey files}
The MetaCam and robot loggers have separate acquisition clocks and file formats. Their original data comprise 63 ROS\,1 bags and 17 ROS\,2 SQLite recordings (352.40\,GB, decimal). We also prepared one time-aligned ROS\,1 bag per route for use with ROS Noetic. The 17 aligned bags contain 11,653,678 messages in 246.70\,GB. Tables~\ref{tab:survey-rates} and~\ref{tab:dog-topics} list every topic in those bags. All 17 topic/type pairs and their message-definition checksums agree across the 17 routes. For each topic, we divide the message count by the logging duration on each route and report the median rate. For a MetaCam recording split across files, the denominator is the sum of the recording spans of its constituent bags. The rate therefore includes acquisition gaps.

\begin{table}[pos=tbp]
\caption{MetaCam topics in the aligned ROS\,1 bags. Rates are medians across routes.}
\label{tab:survey-rates}
\centering\small
\setlength{\tabcolsep}{2.5pt}
\begin{tabularx}{\linewidth}{@{}>{\RaggedRight\arraybackslash}m{.187\linewidth}>{\RaggedRight\arraybackslash}m{.306\linewidth}>{\RaggedRight\arraybackslash}m{.053\linewidth}>{\RaggedRight\arraybackslash}X@{}}
\toprule
Topic & ROS\,1 message type & Hz & Measurement \\
\midrule
{\footnotesize\mbox{\nolinkurl{/livox/lidar}}} & {\footnotesize\mbox{\nolinkurl{sensor_msgs/PointCloud2}}} & 10.0 &
MID-360 returns. Each point carries Cartesian coordinates (m), intensity, a Livox tag, line index and an absolute firing timestamp (double, ns). \\
{\footnotesize\mbox{\nolinkurl{/livox/imu}}} & {\footnotesize\mbox{\nolinkurl{sensor_msgs/Imu}}} & 200.0 &
Angular rate (rad/s) and specific force ($g$). The orientation field does not supply a usable attitude. Convert specific force to m/s$^2$ for estimators that use SI units. \\
{\footnotesize\mbox{\nolinkurl{/camera/left/jpeg}}} & {\footnotesize\mbox{\nolinkurl{sensor_msgs/CompressedImage}}} & 10.0 &
Left fisheye image at $380\times504$ pixels, stored as a JPEG with a timestamp. \\
{\footnotesize\mbox{\nolinkurl{/camera/right/jpeg}}} & {\footnotesize\mbox{\nolinkurl{sensor_msgs/CompressedImage}}} & 10.0 &
Right fisheye JPEG at the same recorded resolution. This is the image stream used in the odometry comparisons. \\
{\footnotesize\mbox{\nolinkurl{/rtk/gnss_soln}}} & {\footnotesize\mbox{\nolinkurl{sensor_msgs/NavSatFix}}} & 10.0 &
Receiver position in WGS~84 (latitude and longitude in degrees, altitude in m), fix status and position-covariance fields. \\
{\footnotesize\mbox{\nolinkurl{/rtk/raw_obs}}} & {\footnotesize\mbox{\nolinkurl{rtk_board_driver/UnicoreRawObsMsg}}} & 10.0 &
Per-signal satellite identifier, pseudorange (m), carrier phase (cycles), Doppler (Hz), carrier-to-noise density (dB-Hz), lock duration (s), tracking flags and code/phase uncertainties. Header fields distinguish receiver GNSS time from local time (ns). \\
\bottomrule
\end{tabularx}
\end{table}

\begin{table}[pos=tbp]
\caption{Robot topics in the aligned ROS\,1 bags. Custom types follow the manufacturer’s \texttt{drdds} message definitions.}
\label{tab:dog-topics}
\centering\small
\setlength{\tabcolsep}{2.5pt}
\begin{tabularx}{\linewidth}{@{}>{\RaggedRight\arraybackslash}m{.187\linewidth}>{\RaggedRight\arraybackslash}m{.306\linewidth}>{\RaggedRight\arraybackslash}m{.053\linewidth}>{\RaggedRight\arraybackslash}X@{}}
\toprule
Topic & ROS\,1 message type & Hz & Measurement \\
\midrule
{\footnotesize\mbox{\nolinkurl{/LIDAR/POINTS}}} & {\footnotesize\mbox{\nolinkurl{sensor_msgs/PointCloud2}}} & 8.4 &
Front scanner. Each return carries $x,y,z$ (m), intensity, ring number and absolute firing time (double, s). \\
{\footnotesize\mbox{\nolinkurl{/LIDAR/POINTS2}}} & {\footnotesize\mbox{\nolinkurl{sensor_msgs/PointCloud2}}} & 8.4 &
Rear scanner with the same point fields. The front and rear views are acquired at distinct times. \\
{\footnotesize\mbox{\nolinkurl{/LIDAR/IMU201}}} & {\footnotesize\mbox{\nolinkurl{sensor_msgs/Imu}}} & 166.3 &
Scanner IMU stream 201. Three-axis angular rate and acceleration, with the standard orientation and covariance slots. \\
{\footnotesize\mbox{\nolinkurl{/LIDAR/IMU202}}} & {\footnotesize\mbox{\nolinkurl{sensor_msgs/Imu}}} & 166.5 &
Scanner IMU stream 202 with the same schema. Repeated or nonmonotone sensor stamps can occur in the scanner IMU streams. \\
{\footnotesize\mbox{\nolinkurl{/IMU}}} & {\footnotesize\mbox{\nolinkurl{sensor_msgs/Imu}}} & 107.8 &
Chassis angular rate (rad/s) and acceleration (m/s$^2$). The angular rates of this stream and the MID-360 IMU are used to align the loggers. \\
{\footnotesize\mbox{\nolinkurl{/JOINTS_DATA}}} & {\footnotesize\mbox{\nolinkurl{drdds/JointsData}}} & 107.8 &
Each motor reports its name, identifier, status word, angle (rad), angular rate (rad/s), torque, and motor and driver temperatures. The packet header contains a frame number and a device timestamp. \\
{\footnotesize\mbox{\nolinkurl{/JOINTS_DATA_10HZ}}} & {\footnotesize\mbox{\nolinkurl{drdds/JointsData}}} & 8.3 &
Lower-rate stream with the same 16-element structure. The topic name denotes its nominal rate. \\
{\footnotesize\mbox{\nolinkurl{/MOTION_INFO}}} & {\footnotesize\mbox{\nolinkurl{drdds/MotionInfo}}} & 14.9 &
Robot-reported longitudinal, lateral and yaw velocities, body height, motion and gait states, payload and remaining range. \\
{\footnotesize\mbox{\nolinkurl{/ODOM}}} & {\footnotesize\mbox{\nolinkurl{nav_msgs/Odometry}}} & 8.4 &
Robot's own odometry estimate. The message contains pose, twist, parent and child frames and covariance fields. \\
{\footnotesize\mbox{\nolinkurl{/GPS}}} & {\footnotesize\mbox{\nolinkurl{drdds/NavSat}}} & 2.0 &
Robot-reported latitude, longitude, altitude, speed, course, fix quality, satellite counts and dilution-of-precision fields. \\
{\footnotesize\mbox{\nolinkurl{/tf}}} & {\footnotesize\mbox{\nolinkurl{tf2_msgs/TFMessage}}} & 8.3 &
Stamped parent-to-child frame transforms containing a translation and rotation quaternion. \\
\bottomrule
\end{tabularx}
\end{table}

Across the 17 bags, the right camera provides 130,776 images, the MID-360 provides 131,007 scans, and the high-rate joint stream provides 1,497,654 packets. The experiment uses motor effort as a relative indicator of wheel loading. The right-camera calibration at the recorded resolution is equidistant, with focal lengths $(149.00,148.95)$ pixels and principal point $(191.15,249.54)$ pixels. The sensor configuration provides the calibrated inter-sensor transformations and the camera projection and distortion parameters. The MID-360 and robot scanners both record a timestamp for each laser return, in nanoseconds and seconds, respectively. The point times support deskew of each scan. Table~\ref{tab:field-files} lists the corresponding survey files, including the rover and base-station observations and the separate RS30 survey.

\begin{table}[pos=tbp]
\caption{Survey files and reference products provided alongside the aligned ROS\,1 bags.}
\label{tab:field-files}
\centering\small
\setlength{\tabcolsep}{4pt}
\begin{tabularx}{\linewidth}{@{}>{\RaggedRight\arraybackslash}m{0.175\linewidth}>{\RaggedRight\arraybackslash}m{0.25\linewidth}>{\RaggedRight\arraybackslash}X@{}}
\toprule
Instrument/product & File and coverage & Information available for reuse \\
\midrule
CPT7 rover & OEM7 binary \texttt{.LOG}, 17 routes &
\texttt{RANGECMP} at 1\,Hz carries raw channel observations, including code, carrier, Doppler and lock information. \texttt{INSPVAX} at 1\,Hz provides the receiver's onboard position, velocity, attitude, status and uncertainty fields. \\
HG4930 inside CPT7 & \texttt{RAWIMUSX} in the same logs, 17 routes &
Time-tagged three-axis delta-angle and delta-velocity counts at 100\,Hz, instrument type and status. The IMU-specific scale factors are required when decoding the binary increments. \\
Navigation conversion & Rover O and N files, 17 routes &
The released O and N files provide rover observation and navigation data for GNSS/SINS processing. \\
GNSS base station & Daily ZIP with RINEX 3.04 observation and navigation files, 17 routes &
Mixed-system observation epochs, station metadata and broadcast satellite ephemerides. The reference station is identified in the file header. Files from routes on one day can refer to the same station session. \\
RS30 field survey & Survey project and scan packets (\texttt{.pcap}), 17 routes &
Raw handheld observations from a separate traverse of each route. The survey projects support map generation, scan matching and map-based localization. \\
RS30 map product & Georeferenced LAS per route &
Independent 3-D geometry for scan matching, map-based localization and comparison of reconstructed surfaces. The four maps used to construct the indoor references contain 960.62 million points in total. \\
Reference output & Position and attitude files, 17 routes &
POSMind position and attitude trajectories at 200\,Hz. \\
\bottomrule
\end{tabularx}
\end{table}

For the CPT7, the receiver's combined position and the original satellite observations can be recovered from the same record. We checked the binary message identifiers, cyclic redundancy checks and inter-epoch spacing in each route log. The raw inertial increments support GNSS/SINS post-processing independently of the MID-360 IMU \citep{novatelrawimusx}. The MetaCam raw-observation topic provides satellite pseudoranges and carrier phases recorded alongside the images and point clouds. A user can change the satellite weighting, handling of tracking loss, or availability of base corrections and compare the resulting trajectory with one obtained from exteroceptive odometry. When testing a GNSS algorithm against the outdoor reference, common rover or base observations should be identified, since using them in both solutions couples their errors.

\subsection{Routes and measurement opportunities}
The 17 routes in Table~\ref{tab:survey-routes} cover paved outdoor areas, grassland, wooded terrain, hillsides, mountain paths, buildings and underground parking facilities. The reference trajectories span 12.54\,km in total. Route length sums three-dimensional displacements along valid portions of the reference trajectory. Vertical range is the difference between the highest and lowest reference positions on a route. It distinguishes routes with little elevation change from multilevel buildings and mountain traverses.

\begin{table}[pos=tbp]
\centering\small
\caption{Route characteristics. Duration is the robot logging span. Distance and vertical range are computed from the reference trajectory.}
\label{tab:survey-routes}
\setlength{\tabcolsep}{4pt}
\begin{tabularx}{\linewidth}{@{}
 >{\hsize=1.30\hsize\linewidth=\hsize\RaggedRight\arraybackslash}X
 >{\hsize=.80\hsize\linewidth=\hsize\RaggedRight\arraybackslash}X
 >{\RaggedRight\arraybackslash}X
 >{\RaggedRight\arraybackslash}X
 >{\hsize=.90\hsize\linewidth=\hsize\RaggedRight\arraybackslash}X@{}}
\toprule
Route & Setting & Duration (s) & Distance (m) & Vertical range (m) \\
\midrule
Basketball Court & Outdoor & 553 & 539.4 & 3.0 \\
Building 01 & Indoor & 1006 & 552.1 & 15.4 \\
Building 02 & Indoor & 623 & 554.3 & 10.0 \\
Grassland & Outdoor & 639 & 613.4 & 1.1 \\
Jungle & Outdoor & 770 & 500.7 & 3.1 \\
Lake & Outdoor & 638 & 573.8 & 4.4 \\
Mountain 01 & Outdoor & 725 & 659.4 & 11.1 \\
Mountain 02 & Outdoor & 923 & 700.0 & 23.0 \\
Playground & Outdoor & 676 & 852.4 & 0.1 \\
Square 01 & Outdoor & 776 & 696.9 & 5.2 \\
Square 02 & Outdoor & 791 & 1026.8 & 5.1 \\
Street 01 & Outdoor & 789 & 660.8 & 5.8 \\
Street 02 & Outdoor & 1084 & 1182.4 & 2.6 \\
Street 03 & Outdoor & 855 & 997.3 & 10.2 \\
Street 04 & Outdoor & 629 & 742.7 & 3.5 \\
UndergroundParking 01 & Indoor & 807 & 933.7 & 6.5 \\
UndergroundParking 02 & Indoor & 666 & 750.6 & 9.7 \\
\bottomrule
\end{tabularx}
\end{table}

\begin{figure}[pos=tbp]
\centering
\includegraphics[width=0.98\linewidth]{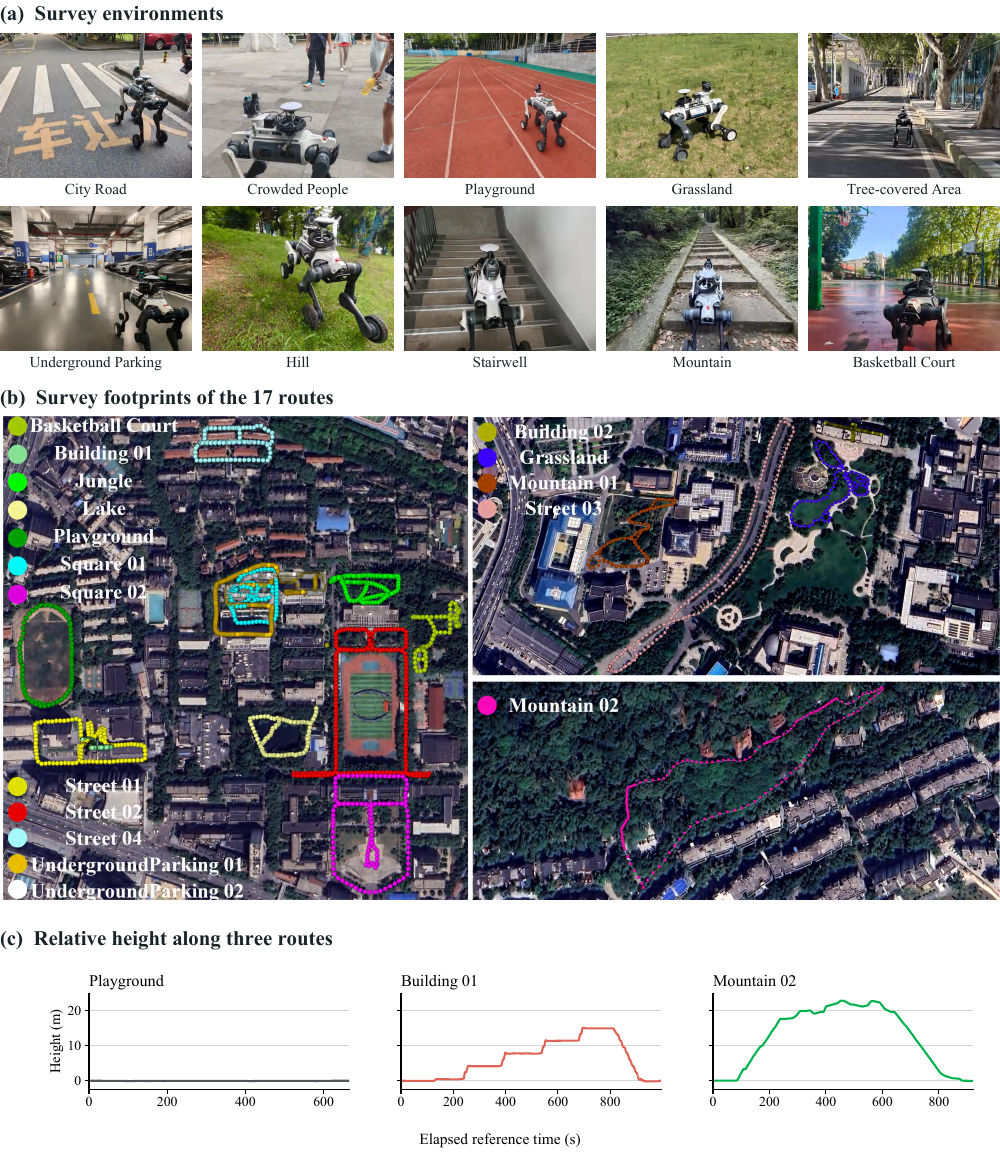}
\caption{Survey environments and routes. (a) Field photographs. (b) Horizontal footprints of all 17 routes. (c) Reference height profiles for Playground, Building 01 and Mountain 02, relative to each route’s first plotted sample.}
\label{fig:survey-scenes}
\end{figure}

Figure~\ref{fig:survey-scenes} shows the field environments, all 17 route footprints and relative height over time for three routes. Playground provides 852\,m of trajectory with a vertical range of about 0.1\,m. It separates the wheel-speed evidence during level motion from the large vertical excursions recorded elsewhere. Mountain 02 has the largest vertical range (23.0\,m), while Grassland has only 1.1\,m over 613\,m of measured travel. Terrain material and relief can therefore be examined separately. Building 01 links corridors with repeated stair ascents and descents within a 15.4\,m vertical span. The height profile distinguishes floors that overlap in the horizontal projection. Synchronized motor records show how wheel support changes between them. UndergroundParking 01 and UndergroundParking 02 combine long indoor motion (934 and 751\,m of sampled trajectory) with separate dense surveys of the enclosing geometry.

\subsection{Time registration}
The robot and MetaCam start recording independently. To express both streams on the MetaCam clock, we first relate motor device time to robot-recorder time using the arrival times of the high-rate joint packets. We then estimate a constant time offset for each route by registering the angular rates measured by the two rigidly mounted IMUs. The aligned bags preserve MetaCam timestamps and shift the robot message and laser firing times by the route offset. On Jungle, for example, the robot IMU begins 2.61\,s before the MID-360 IMU even after alignment. The original motor timestamps are retained.

Receiver timestamps paired with local timestamps relate the reference trajectory to the MetaCam clock. For the contact observations, joint activity and wheel-derived angular motion provide an additional check on motor-to-IMU timing near touchdown.

\subsection{Construction and quality of the trajectory reference}
\label{sec:reference}
\begin{figure}[pos=tbp]
\centering
\includegraphics[width=0.98\linewidth]{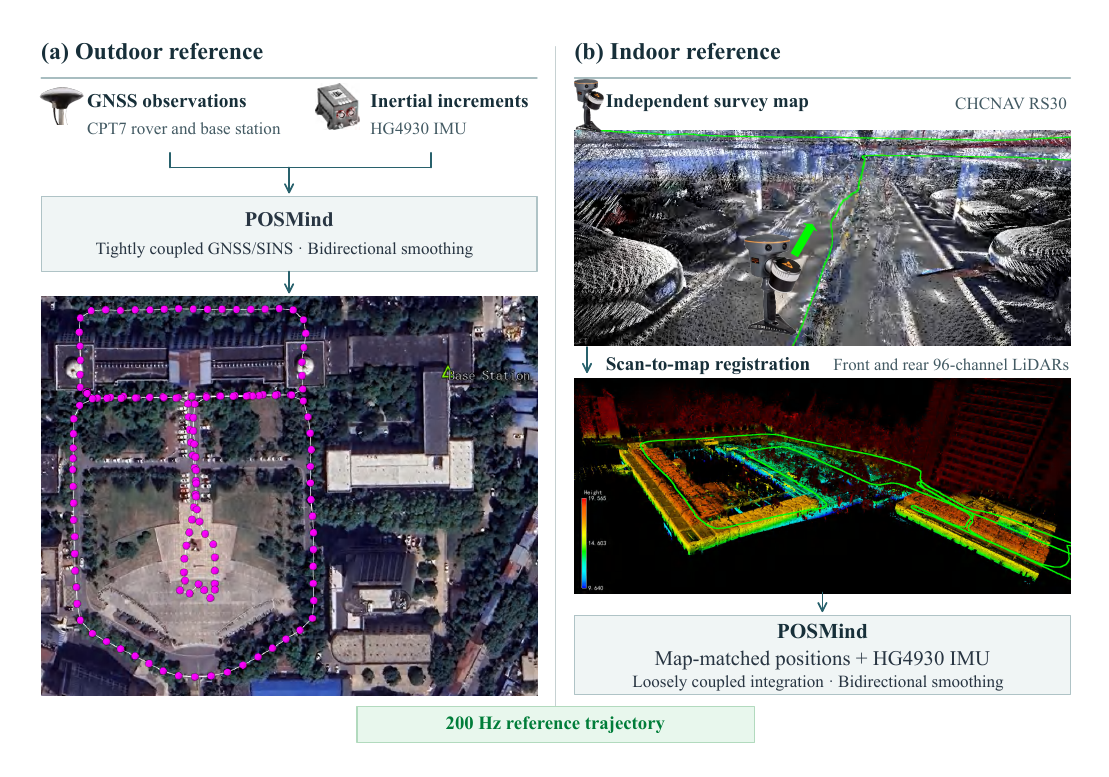}
\caption{POSMind workflows for the 200\,Hz references. (a) Tightly coupled GNSS/SINS using CPT7 rover and base-station observations with HG4930 measurements. (b) Loosely coupled integration of RS30 scan-to-map positions and HG4930 measurements. Both workflows use bidirectional smoothing.}
\label{fig:reference-workflow}
\end{figure}

Figure~\ref{fig:reference-workflow} illustrates the reference workflow. POSMind processes the outdoor CPT7 rover and base-station observations together with HG4930 IMU measurements using tightly coupled GNSS/SINS and bidirectional smoothing. Indoors, front and rear 96-channel scans are matched to the RS30 survey map. POSMind combines the matched positions with HG4930 IMU measurements in a loosely coupled solution and smooths the trajectory in both directions \citep{zhuposmind2024}. The reference trajectories are provided at 200\,Hz.

The indoor processor reports east, north and up position standard deviations at each output epoch. The median three-dimensional formal position standard deviation ranges from 2.34 to 2.51\,cm across the four routes (Table~\ref{tab:ref-quality}).

\begin{table}[pos=tbp]
\caption{Median formal 3D position standard deviation of the indoor POSMind references.}
\label{tab:ref-quality}
\centering\small
\setlength{\tabcolsep}{4pt}
\begin{tabularx}{\linewidth}{@{}>{\RaggedRight\arraybackslash}X>{\RaggedRight\arraybackslash}X@{}}
\toprule
Route & Median formal 3D position SD (m) \\
\midrule
Building 01 & 0.0245 \\
Building 02 & 0.0251 \\
UndergroundParking 01 & 0.0234 \\
UndergroundParking 02 & 0.0234 \\
\bottomrule
\end{tabularx}
\end{table}

\section{WLR-LIVO: odometry from wheel--ground contact}
\label{sec:method}
\begin{figure}[pos=tbp]
\centering
\includegraphics[width=0.98\linewidth]{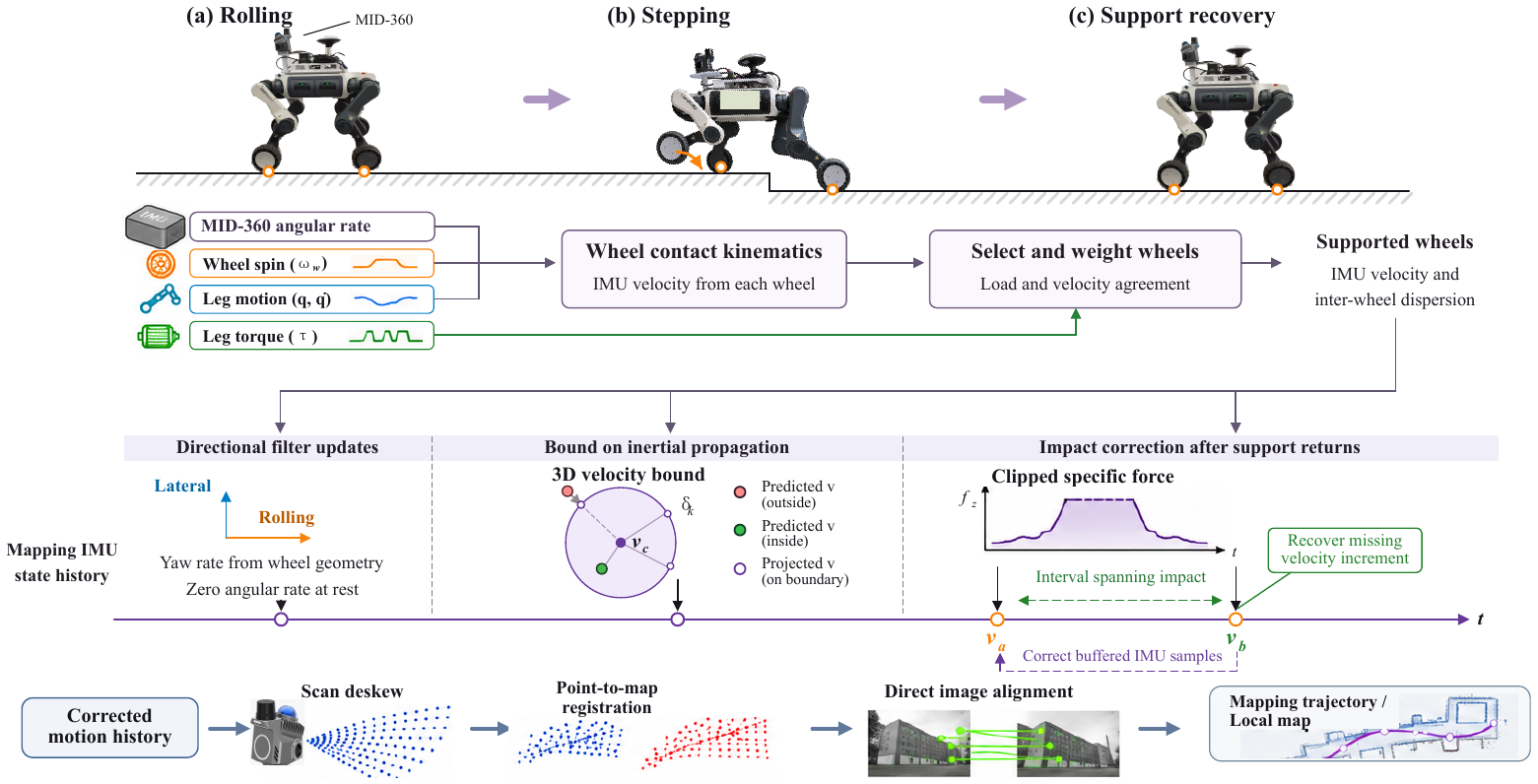}
\caption{WLR-LIVO overview. Wheel spin, leg motion and MID-360 angular rate give a candidate IMU velocity for each wheel. Motor effort and agreement among the candidates identify supporting wheels. The supported velocity supplies (a) directional observations during rolling, (b) a propagation bound during stepping and (c) the missing velocity increment at a clipped touchdown. The resulting trajectory drives scan deskew, LiDAR registration and image alignment.}
\label{fig:method}
\end{figure}

A wheel at the edge of a stair can keep turning as its load transfers to the wheels below. The same encoder reading can therefore accompany forward travel, retraction of a leg, or free rotation above the tread. The quantity of interest is the motion of the MID-360 IMU, from which the scanner trajectory follows through the calibrated extrinsic transform. WLR-LIVO expresses the kinematics of each wheel at the MID-360 IMU and checks whether other loaded wheels support the implied velocity. During sustained rolling, this relation measures components of body motion. As the legs step, it bounds the velocity used to deskew a scan. When a landing clips the accelerometer, two supported velocities constrain the change in velocity through the impact. Figure~\ref{fig:method} shows how the wheel-leg measurements constrain the MID-360 IMU trajectory as support changes.

\subsection{Velocity of the MID-360 IMU from wheel-leg kinematics}
Let $W$, $B$ and $I$ denote the mapping frame, chassis frame and MID-360 IMU frame. The rotation $R_{AB}$ maps a vector expressed in $B$ into $A$. We estimate the IMU pose $(R_{WI},p_I^W)$, velocity $v_I^W$, and gyroscope and accelerometer biases $(b_g,b_a)$ within FAST-LIVO2 \citep{zheng}. The wheel radius, the body-to-IMU lever arm and the mounting orientations used for the contact observations are calibrated once and held fixed across traverses.

For wheel $i$, the leg configuration $q_i$ determines its hub position $c_i$, hub Jacobian $J_i$ and unit axle $a_i$, all expressed in $B$. Let $\omega_{\mathrm{rel},i}$ be the angular velocity of the wheel relative to the chassis, including leg articulation and wheel spin. The four hub positions define a local support plane. We take its upward normal $n$ from the fore--aft and transverse differences of the paired hubs. Projecting $n$ onto the wheel plane places the nominal contact point on the rim. For radius $r$ and body-to-IMU lever arm $\ell$, the hub-to-contact and IMU-to-contact vectors are
\begin{equation}
 \rho_i=-r\,\frac{(I_3-a_i a_i^\top)n}{\|(I_3-a_i a_i^\top)n\|},
 \qquad d_i=c_i+\rho_i-\ell .
 \label{eq:radial}
\end{equation}

At an instant of rolling without slip, the rim material point touching the surface is stationary in $W$. IMU translation, chassis rotation about the IMU, leg-induced hub translation and rim rotation about the hub all contribute to the velocity of that material point. Their sum vanishes. Solving for the IMU velocity expressed in $B$ gives the candidate
\begin{equation}
 u_i^B=-J_i\dot q_i-\omega_{\mathrm{rel},i}\times\rho_i
                    -\omega_B^B\times d_i ,
 \label{eq:contact}
\end{equation}
where $\omega_B^B$ comes from the bias-corrected MID-360 gyroscope. On level ground with the legs held still, the tangential wheel speed accounts for most of the translation. When a rear leg folds over a stair edge, $J_i\dot q_i$ can have a large vertical component. Equation~\eqref{eq:contact} assigns that motion to the hub before inferring the motion of the scanner. The rim point in this equation changes as the wheel turns. No material point is assumed to stay fixed throughout a support phase.

\begin{figure}[pos=tbp]
\centering
\includegraphics[width=\linewidth]{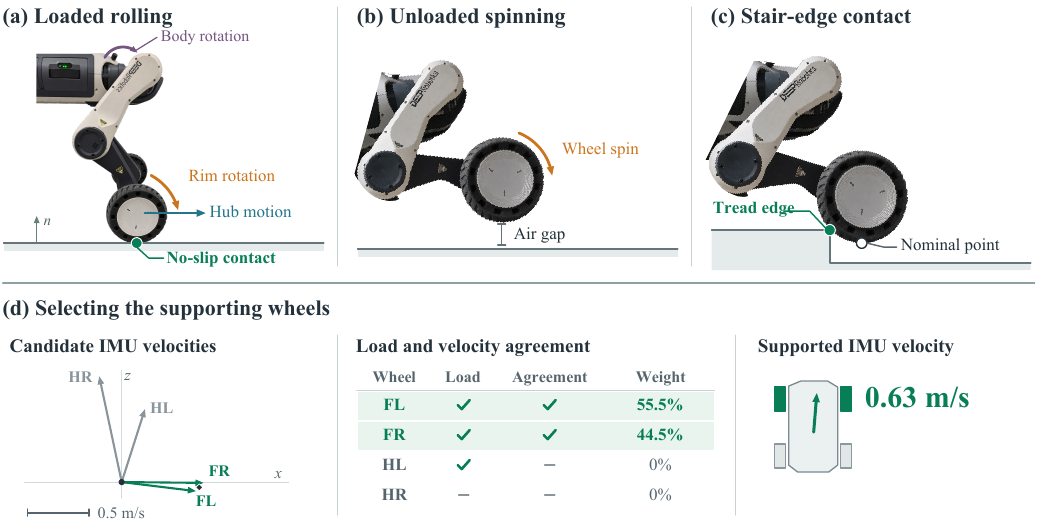}
\caption{Wheel contact and candidate IMU velocities. (a) For a loaded wheel, hub motion, rim rotation and chassis rotation enter the no-slip relation. The arrow $n$ denotes the support-plane normal. (b) An unloaded wheel can spin freely. (c) At a stair edge, contact can shift from the nominal rim point. (d) Forward and vertical components of the four candidate velocities on Square 02. The front pair passes both the load and agreement checks, giving a weighted 3D speed of 0.63\,m/s.}
\label{fig:wheel-contact}
\end{figure}

Figure~\ref{fig:wheel-contact} illustrates how support changes the interpretation of wheel spin. The four arrows in panel (d) represent candidate velocities of the same IMU in the chassis frame.

Contact is inferred from two observations. The leg motor torques indicate whether a wheel can carry load, and agreement between independently articulated wheels tests the velocity it implies. With leg torque vector $\tau_i$, define
\begin{equation}
 j_i=J_i^\top n,\qquad
 F_i=\frac{|j_i^\top\tau_i|}{\max(j_i^\top j_i,\epsilon_J)},\qquad
 e_i=\min_{h\ne i}\|u_i^B-u_h^B\|.
 \label{eq:load}
\end{equation}
Here $j_i$ is the joint torque pattern of a unit normal load. The scalar $F_i$ measures the projection of the observed torques onto that pattern, and $\epsilon_J>0$ regularizes configurations with weak leverage. We retain wheels that carry appreciable load relative to the other legs and agree in velocity with at least one other wheel. For the retained set $\mathcal S$, the contact velocity and its dispersion are
\begin{align}
 w_i &\ \propto\ \frac{\min(F_i,F_c)}{1+(e_i/e_0)^2}, \quad i\in\mathcal S,
 \qquad \sum_{i\in\mathcal S} w_i=1, \nonumber\\
 \bar u^B&=\sum_{i\in\mathcal S}w_i u_i^B,\qquad
 s^2=\sum_{i\in\mathcal S}w_i\|u_i^B-\bar u^B\|^2 .
 \label{eq:consensus}
\end{align}
$F_c$ caps the influence of a single loaded leg and $e_0$ sets the velocity scale for agreement. A supporting pair can survive this test while the other pair is lifted. A large $s$ signals conflicting motion estimates among the retained wheels. Several wheels slipping together can still agree, a physical ambiguity that also affects conventional wheel odometry.

\subsection{Velocity change across a clipped landing}
\begin{figure}[pos=tbp]
\centering
\includegraphics[width=\linewidth]{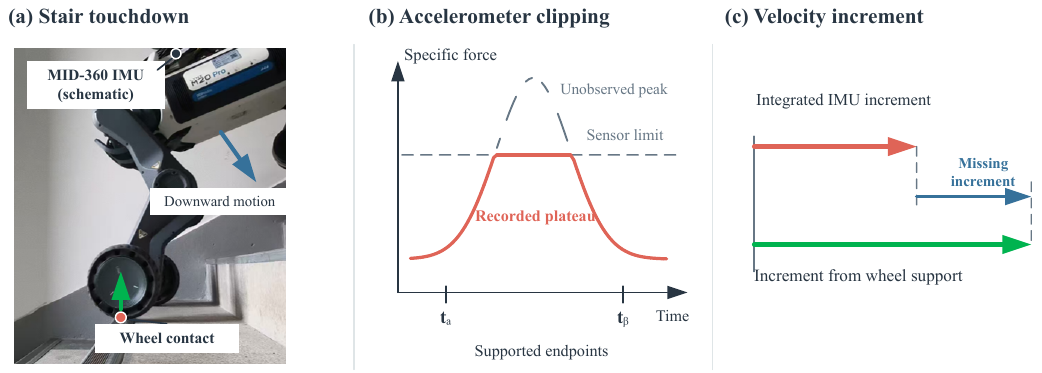}
\caption{Wheel-supported reconstruction of the velocity increment at landing. (a) Downward chassis motion and wheel contact at a stair. (b) The recorded force plateaus at the accelerometer limit. The dashed curve represents the unobserved peak between the supported endpoints. (c) The missing increment is the difference between the wheel-supported and integrated IMU increments, shown for one component of Eq.~\eqref{eq:impulse}.}
\label{fig:impact-increment}
\end{figure}

At touchdown, an accelerometer driven beyond its range records the sign and duration of clipping but loses part of the specific-force integral. The missing area changes the predicted velocity used to place the next scan. Two reliable contact velocities bracketing the landing constrain the total change in velocity even when the peak acceleration is unknown (Fig.~\ref{fig:impact-increment}).

Let $t_a$ and $t_b$ be supported instants before and after a group of clipped samples. A cluster of impacts may share its two endpoints if support does not recover between them. We form each endpoint velocity from nearby supported wheel measurements and use gyro integration to express both velocities and the measured specific force $f_m$ in a common local frame $L$. Writing the endpoint velocities as $\bar v_a^L,\bar v_b^L$, the increment missing from inertial integration is estimated by
\begin{equation}
 y=(\bar v_b^L-\bar v_a^L)
   -\int_{t_a}^{t_b}R_{LI}(t) f_m(t)\,\mathrm dt
   -g^L(t_b-t_a).
 \label{eq:impulse}
\end{equation}
The local gravity term is estimated over preceding supported intervals with unclipped accelerations. The change in orientation through the landing matters here. A body-axis acceleration before and after chassis pitch can project onto different directions in $L$. Expressing the two mechanical velocities and the inertial integral in that same frame makes their difference an estimate of the missing impulse per unit mass.

To distribute the increment over the affected samples, group them by clipped axis and sign. For group $j$, let $\mathcal S_j$ contain its sample indices, $e_{d(j)}$ denote its axis and $\sigma_j$ its sign. A nonnegative, unit-mean profile $h_{kj}$ uses the duration and flanks of the measured pulse. The velocity change produced by unit missing acceleration in that group is the column $A_j$. The amplitudes are recovered jointly by
\begin{align}
 A_j&=\sum_{k\in\mathcal S_j}R_{LI,k}\,e_{d(j)}\,\sigma_j h_{kj}\Delta t_k,
 \qquad A=[A_1\,\cdots\,A_m],\nonumber\\
 \hat\alpha&=\underset{0\le\alpha\le\alpha_{\max}}{\arg\min}
       \|A\alpha-y\|^2+\lambda^2\|\alpha\|^2 .
 \label{eq:ridge}
\end{align}
Adjacent pulses or different axes can contribute almost parallel columns to $A$. In that case the endpoints constrain their combined impulse more strongly than its allocation between axes. The regularizer limits corrections that are weakly determined and increases with endpoint dispersion and uncertainty in gravity. We add the bounded, signed contributions to the corresponding clipped samples to obtain $f^\star$. All other samples retain their measured value.

At touchdown, WLR-LIVO retains the last supported velocity and the affected IMU samples in its online buffer. Once support returns at $t_b$, the second velocity closes the interval and the correction is applied to the buffered IMU samples in $[t_a,t_b]$. Propagation then proceeds in acquisition order before the affected scan is deskewed. The correction thus becomes available at the second endpoint. When support is insufficient, propagation uses the measured specific force.

\subsection{Velocity constraints between landings}
Between impacts, the same contact relation constrains motion according to the support pattern. During stepping, wheels with brief overlap in support can supply consistent estimates of chassis velocity. Sustained rolling allows repeated measurements along a wheel's rolling and lateral directions. We use the former to bound inertial propagation and the latter to update the corresponding components of the state.

\subsubsection{Propagation during changes of support}
Let $v_k^W,p_k^W$ be the velocity and position at the start of an inertial step of duration $\Delta t$. With the specific force from the preceding construction, the translational prediction is
\begin{equation}
 a_k^W=R_{WI,k}(f^\star_k-b_a)+g^W,\quad
 v^-=v_k^W+a_k^W\Delta t,\quad
 p^-=p_k^W+v_k^W\Delta t+\tfrac12 a_k^W\Delta t^2 .
 \label{eq:step-prop}
\end{equation}
During a step we require evidence of active leg articulation and successive, recent motor observations with at least two supporting wheels. Their velocities must agree over time and their within-sample dispersion must satisfy $s<s_{\max}$. Let $v_c=R_{WI}R_{IB}\bar u^B$ be the supported velocity in the mapping frame, and $\tau$ the age of the observation at propagation. A ball around $v_c$ describes the velocities consistent with this transient support,
\begin{equation}
 \mathcal C_k=\{v:\|v-v_c\|\le\delta_k\},\qquad
 \delta_k=\delta_0+\kappa_s s+a_{\mathrm{age}}\tau .
 \label{eq:ball}
\end{equation}
The tolerance $\delta_0$ accounts for nominal error, $\kappa_s$ scales disagreement among wheels, and $a_{\mathrm{age}}\tau$ allows for motion since the observation. All three terms have units of velocity. A wheel at a tread edge, for example, may carry weight while its actual contact point moves away from the nominal point in Eq.~\eqref{eq:radial}. The allowance admits small differences from this source without compelling the IMU to follow every change in the kinematic velocity.

\begin{figure}[pos=tbp]
\centering
\includegraphics[width=\linewidth]{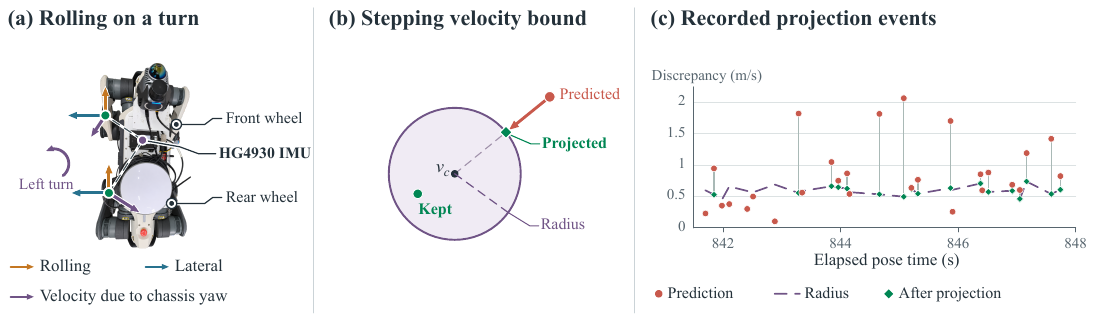}
\caption{Contact constraints during rolling and stepping. (a) Rolling and lateral directions and the velocity induced by chassis yaw in a turn. The HG4930 is shown as part of the survey rig. (b) A prediction outside the admissible velocity ball is projected to its boundary. (c) Velocity discrepancy before and after projection and the admissible radius during a Building 01 descent.}
\label{fig:velocity-projection}
\end{figure}

We take the closest admissible velocity to the inertial prediction,
\begin{equation}
 v^+=\operatorname*{arg\,min}_{v\in\mathcal C_k}\|v-v^-\|^2
 =\begin{cases}
 v^-,& \|v^--v_c\|\le\delta_k,\\
 v_c+\delta_k\,\dfrac{v^--v_c}{\|v^--v_c\|},&\text{otherwise}.
 \end{cases}
 \label{eq:project}
\end{equation}
This projection removes only the excess component along the direction of disagreement. Over a valid short propagation step its positional contribution is $p^+=p^-+\tfrac12\Delta t(v^+-v^-)$. The resulting pose enters the motion history for deskew. The projection bounds the propagated velocity while covariance propagation follows FAST-LIVO2. Figure~\ref{fig:velocity-projection}(b, c) illustrates the bound and its action over recorded stepping events.

\subsubsection{Directional observations during rolling and rest}
During rolling, wheel spin principally constrains motion along the rolling direction (Fig.~\ref{fig:velocity-projection}(a)). Lateral motion is also constrained by the axle geometry, although tyre scrub weakens that information on turns. For each supporting wheel choose a unit direction $a_i'$ in the body plane along rolling or transverse to it, and set $b_i=-J_i\dot q_i-\omega_{\mathrm{rel},i}\times\rho_i$. Projecting Eq.~\eqref{eq:contact} onto these directions and summing yields the scalar observation
\begin{align}
 z &= A_v^\top R_{WI}^\top v_I^W + A_\omega^\top(\omega_m^I-b_g)+\epsilon ,
 \label{eq:rows}\\
 z&=\sum_i w_i\,{a_i'}^\top b_i,\quad
 A_v=R_{IB}\sum_i w_i a_i',\quad
 A_\omega=R_{IB}\sum_i w_i(d_i\times a_i') .\nonumber
\end{align}
Here $\omega_m^I$ is the MID-360 gyroscope measurement, $\epsilon$ the observation error, and the sums run over supporting wheels. The term $A_\omega$ accounts for the different velocities of the front and rear wheel contacts when the chassis turns. We use the calibrated rolling direction and accept a directional observation only for persistent support. Lateral dispersion and turning increase the uncertainty assigned to the lateral component.

The contact relation also gives a kinematic yaw rate. Write $r_i=c_i+\rho_i$ and let tildes denote differences from the four-wheel mean. Subtracting the mean eliminates the translational term from $b_i$, leaving $\tilde b_i\simeq\omega_B^B\times\tilde r_i$. The least-squares normal equations are
\begin{equation}
 \left[\sum_i\big(\|\tilde r_i\|^2 I_3-\tilde r_i\tilde r_i^\top\big)\right]\hat\omega
 =\sum_i\tilde r_i\times\tilde b_i .
 \label{eq:yawfit}
\end{equation}
A well-conditioned fit with mutually consistent contact heights supplies an observation of rotation about the calibrated vertical axis. When both the limbs and chassis remain still, zero angular rate constrains the gyroscope bias on all three axes. We separate these observations in time from impact corrections, screen them by their innovations and apply the accepted components in the native error-state filter. Rolling observations and stepping bounds act on different components of the propagated state, according to which wheels support the chassis.

\subsection{Contact-constrained motion in the local map}
Each laser return depends on the sensor pose at its firing time. For a return $x^{L_s}$ in the laser frame $L_s$ at time $t$, its position in the mapping frame is
\begin{equation}
 x^W(t)=p_I^W(t)+R_{WI}(t)\big(R_{I L_s}x^{L_s}+t_{I L_s}\big).
 \label{eq:mapping-return}
\end{equation}
The contact constraints enter this expression through one propagated trajectory. Across a clipped landing, the corrected force revises the integrated displacement. As the legs exchange support, the velocity bound acts on each accepted propagation step before the pose is used to undo motion within a scan. A sustained rolling observation updates the measured components of velocity and angular rate. LiDAR registration and direct image alignment then act on this common trajectory using the original FAST-LIVO2 measurement functions. On stairs, an error in velocity during descent changes both the height assigned to the next landing and the placement of returns acquired along the way. Table~\ref{tab:method-evidence} relates each trajectory constraint to the support needed to apply it.

\begin{table*}[pos=tbp]
\centering\small
\caption{Wheel--ground contact evidence and the corresponding estimator constraints.}
\label{tab:method-evidence}
\begin{tabularx}{\linewidth}{@{}>{\RaggedRight\arraybackslash}m{.17\linewidth}>{\RaggedRight\arraybackslash}m{.34\linewidth}>{\RaggedRight\arraybackslash}X@{}}
\toprule
Motion & Kinematic evidence & Quantity constrained \\
\midrule
Landing & Supported velocities before and after clipped acceleration & Velocity increment over the interval, through the missing specific-force integral \\
Stepping & Agreement of recently loaded wheels as the legs move & Admissible three-dimensional velocity at propagation \\
Rolling & Sustained support along consistent wheel directions & Rolling and lateral velocity, and yaw rate from four-wheel geometry \\
Rest & Persistent low wheel, joint and gyroscope activity & Angular rate on all three IMU axes \\
\bottomrule
\end{tabularx}
\end{table*}

\section{Experimental evaluation}
\label{sec:results}

\subsection{Survey tasks and evaluation protocol}

We evaluate the estimated MID-360 IMU trajectories against the 200\,Hz POSMind references on all 17 SmartPNT-WLR routes. The benchmark measures position error over complete routes. The stair and touchdown analyses examine height changes between floors and velocity changes across impacts.

Let $\mathbf p_k$ denote a position from the 200\,Hz POSMind reference and $\hat{\mathbf p}_k$ the estimated position interpolated at the same timestamp. We use linear interpolation between time-adjacent poses whose separation is at most $0.5$\,s. Let $\mathcal K_s$ contain the times supported on route $s$. We fit one rotation $\mathbf R_s\in SO(3)$ and translation $\mathbf t_s\in\mathbb R^3$ to each trajectory over $\mathcal K_s$ by ordinary least squares, with scale fixed at one. We report absolute trajectory error (ATE) as the translational RMSE
\begin{equation}
 E_s=\left(\frac{1}{|\mathcal K_s|}\sum_{k\in\mathcal K_s}
 \left\|\mathbf R_s\hat{\mathbf p}_k+\mathbf t_s-\mathbf p_k\right\|_2^2\right)^{1/2}.
 \label{eq:results-ate}
\end{equation}
We report the percentage reduction relative to FAST-LIVO2 using the arithmetic mean of the 17 route ATEs. Table~\ref{tab:route-eval} also reports the root mean square of the route ATEs, $\bigl(\sum_{s=1}^{17}E_s^2/17\bigr)^{1/2}$, for estimators scored on all 17 routes.

FAST-LIVO2 and WLR-LIVO use the same LiDAR, right-camera and IMU streams, camera model and original FAST-LIVO2 visual frontend. Both run with loop closure disabled. WLR-LIVO incorporates wheel and leg motor measurements during real-time processing. The paired and ablation comparisons use common timestamps from the 200\,Hz POSMind reference trajectories.

The benchmark also includes VINS-Mono, LIO-SAM, R3LIVE, LVI-SAM and Leg-KILO 2.0. The SAM adapters preserve Livox point times and scan lines and provide an IMU orientation estimate from gyro integration with gravity-based tilt correction. VINS-Mono runs in monocular--inertial mode. The Leg-KILO 2.0 adapter supplies stationary contacts when a leg is loaded and its wheel is nearly stationary.

\subsection{Whole-route accuracy and trajectory coverage}

\begin{table}[pos=tbp]
\centering
\caption{Translational ATE (m) by route. FAST-LIVO2 and WLR-LIVO are scored at common reference times. The superscript $i$ marks indoor routes.}
\label{tab:route-eval}
\footnotesize
\setlength{\tabcolsep}{1.5pt}
\renewcommand{\arraystretch}{1.10}
\begin{tabular*}{\linewidth}{@{\extracolsep{\fill}}*{8}{l}@{}}
\toprule
Route & VINS-Mono & LIO-SAM & R3LIVE & LVI-SAM & Leg-KILO 2.0 & FAST-LIVO2 & WLR-LIVO \\
\midrule
Basketball Court & Failed & 0.563 & 33.934 & 139.511 & 0.529 & 4.376 & 4.155 \\
Building 01$^{i}$ & Failed & Failed & Failed & Failed & Failed & 34.976 & 7.849 \\
Building 02$^{i}$ & Failed & Failed & 57.552 & Failed & Failed & 0.207 & 0.208 \\
Grassland & Failed & 0.163 & 56.613 & Failed & Failed & 0.181 & 0.184 \\
Jungle & Failed & Failed & 0.451 & Failed & Failed & 3.478 & 1.148 \\
Lake & Failed & 1.002 & 31.566 & 75.772 & Failed & 0.908 & 0.912 \\
Mountain 01 & Failed & 0.193 & 76.206 & Failed & Failed & 0.099 & 0.104 \\
Mountain 02 & Failed & 5.673 & 3.164 & Failed & Failed & 2.252 & 2.173 \\
Playground & Failed & 2.319 & 2.367 & Failed & 2.382 & 1.828 & 1.871 \\
Square 01 & Failed & Failed & 2.011 & 82.235 & 69.060 & 0.229 & 0.227 \\
Square 02 & Failed & Failed & 50.618 & 84.963 & 8.770 & 42.291 & 1.730 \\
Street 01 & Failed & 2.297 & 3.426 & 108.547 & 2.247 & 2.221 & 2.220 \\
Street 02 & Failed & 2.192 & 2.482 & Failed & 1.076 & 0.746 & 0.691 \\
Street 03 & Failed & 1.601 & 1.715 & Failed & 1.732 & 1.611 & 1.595 \\
Street 04 & Failed & 2.101 & 0.678 & Failed & 0.781 & 0.829 & 0.792 \\
UndergroundParking 01$^{i}$ & 41.775 & 1.035 & 1.513 & 10.898 & 1.242 & 1.453 & 1.354 \\
UndergroundParking 02$^{i}$ & Failed & 0.792 & 0.573 & 5.069 & 0.698 & 0.848 & 0.856 \\
\midrule
Scored routes & 1 & 12 & 16 & 7 & 10 & 17 & 17 \\
RMS (m) & -- & -- & -- & -- & -- & 13.425 & 2.468 \\
\bottomrule
\end{tabular*}
\par\smallskip\begin{minipage}{\linewidth}\footnotesize Failed indicates insufficient trajectory coverage, an incomplete run, or a reset or gross-motion flag. RMS is the root mean square of the 17 route ATEs and is reported only for complete columns.\end{minipage}
\end{table}

Table~\ref{tab:route-eval} reports a numerical ATE for each accepted route trajectory. For the comparison baselines, acceptance requires coverage of at least 90\% of both the capture interval and the eligible reference times, a final gap of at most 2\,s, and passage of the reset and gross-motion checks. FAST-LIVO2 and WLR-LIVO use the same reference times within each route. These paired scores quantify the observed ATE difference for each route.

FAST-LIVO2 and WLR-LIVO meet the scoring criteria on all 17 routes, followed by R3LIVE (16), LIO-SAM (12), Leg-KILO 2.0 (10) and LVI-SAM (7). VINS-Mono meets the criteria on UndergroundParking 01.

\subsection{Magnitude and distribution of the position error}

\begin{figure}[pos=tbp]
\centering
\includegraphics[width=\linewidth]{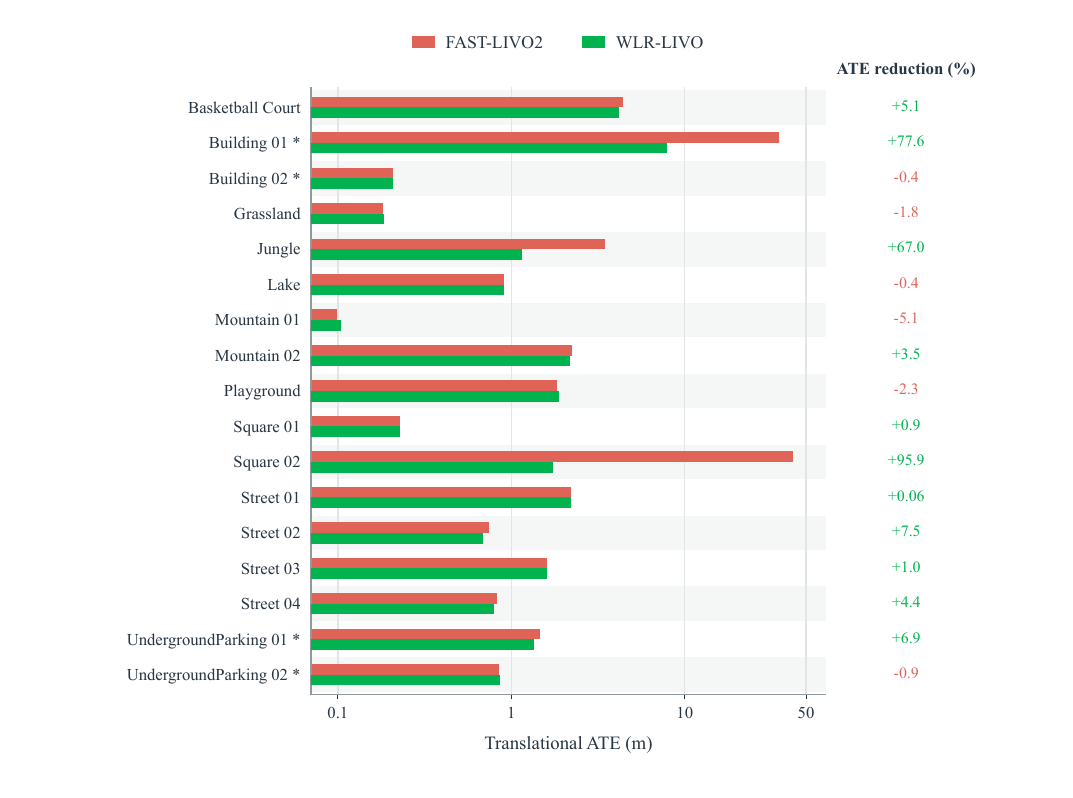}
\caption{Route ATE for FAST-LIVO2 and WLR-LIVO. Bars show ATE on a logarithmic scale. The percentages give the ATE reduction relative to FAST-LIVO2. Asterisks mark indoor routes.}
\label{fig:paired-errors}
\end{figure}

WLR-LIVO reduces mean ATE by 71.5\%, from 5.796 to 1.651\,m, and improves 11 of 17 routes (Table~\ref{tab:route-eval}). Even after excluding Square 02 and Building 01, the two routes with the largest gains, WLR-LIVO still reduces mean ATE by 13.1\% across the remaining 15 routes. Five of the six increases are below 0.01\,m, and the largest is about 0.04\,m on Playground (Fig.~\ref{fig:paired-errors}).

\begin{figure}[pos=tbp]
\centering
\includegraphics[width=\linewidth]{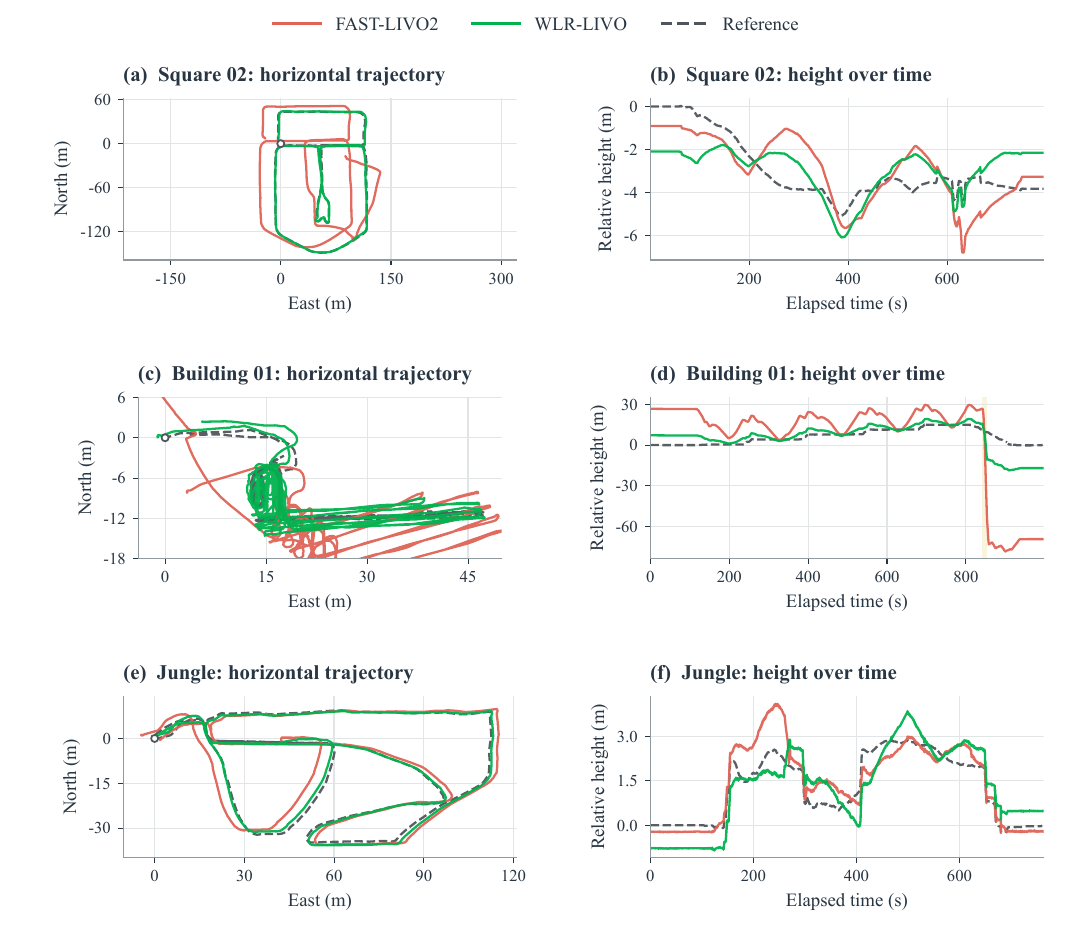}
\caption{Horizontally projected trajectories and height profiles on Square 02 (a, b), Building 01 (c, d) and Jungle (e, f). Heights are relative to the initial reference position. Panel (c) focuses on the building footprint. Each estimate uses the whole-route alignment. The Building 01 and Jungle plots include intermediate IMU propagation states.}
\label{fig:survey-paths}
\end{figure}

Figure~\ref{fig:survey-paths} compares the estimated and reference trajectories on Square 02, Building 01 and Jungle, where ATE decreases by 40.56, 27.13 and 2.33\,m, respectively.

\subsection{Sensor observations during locomotion transitions}

Across the 13 outdoor routes, 0.373\% of accelerometer samples reach the observed output limit near $\pm4g$. Clipping appears in 93.8\% of moving one-second windows with at least two active legs and in 1.0\% of nearly level, straight windows with low leg motion. These groups are defined from joint speed and reference motion. The contrast links the local clipping tests to stepping in the field recordings.

On Jungle, the MID-360 records 101 LiDAR scans and 2,010 IMU samples during a 10.050\,s interval between right-camera frames. Image timestamps schedule joint mapping updates in the evaluated configuration. Figure~\ref{fig:survey-paths}(e, f) includes IMU propagation states for visualization between these updates. The whole-route ATE uses the mapping poses and decreases from 3.478 to 1.148\,m.

\subsection{Height transfer between stair landings}

Building 01 traverses stairs and landings on several floors. During one descent, the cameras record an 11.655\,s interval between frames, while the LiDAR and IMU continue recording. The stepping constraint adjusts the propagated velocity on 18 of the 27 checks during this interval, as illustrated in Fig.~\ref{fig:velocity-projection}(c).

\begin{figure}[pos=tbp]
\centering
\includegraphics[width=\linewidth]{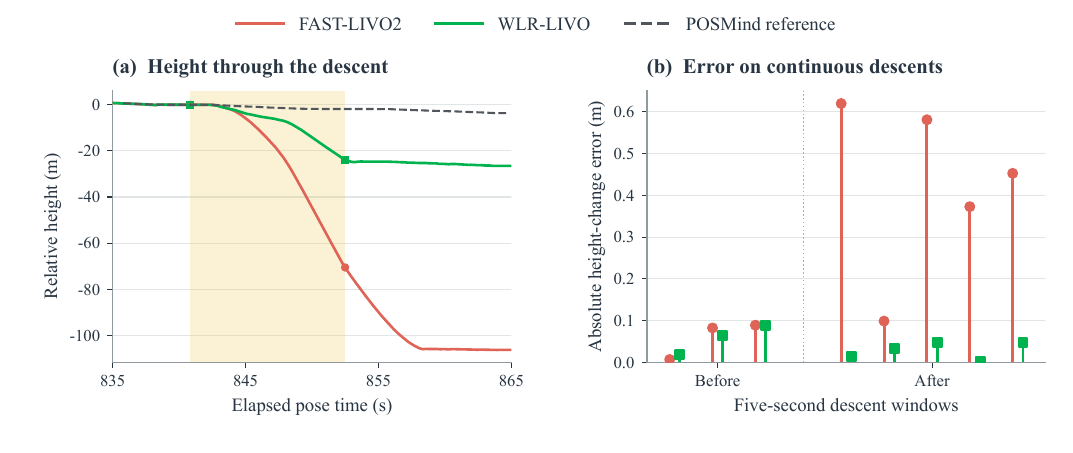}
\caption{Height estimation on Building 01. (a) Height profiles aligned using poses before 840\,s. Shading marks the interval between camera frames, and intermediate IMU states show the propagated height. (b) Absolute height-change error over eight five-second descents, grouped by time relative to the shaded interval.}
\label{fig:stair-sequence}
\end{figure}

We align both trajectories to POSMind using the portion before 840\,s and hold the transform fixed through the descent (Fig.~\ref{fig:stair-sequence}(a)). The reference descends 1.846\,m between the two images. FAST-LIVO2 estimates a 70.545\,m descent, and WLR-LIVO reduces this to 23.869\,m. Over the next seven seconds, the reference descends 0.822\,m. WLR-LIVO estimates 1.778\,m, compared with 33.766\,m for FAST-LIVO2.

In five continuous five-second descent windows after the camera interval, WLR-LIVO reduces height-change RMSE from 0.464 to 0.034\,m (Fig.~\ref{fig:stair-sequence}(b)). For the three qualifying windows before the interval, the corresponding values are 0.070 and 0.065\,m. This comparison shows that the height benefit also appears in intervals with continuous mapping poses.

With the pre-descent alignment held fixed, WLR-LIVO reduces the vertical RMSE after 862\,s from 100.815 to 22.920\,m (Table~\ref{tab:stair-datum}).

\begin{table}[pos=tbp]
\centering
\caption{Position RMSE (m) on Building 01. For each estimator, the transform fitted before 840\,s is held fixed in both time intervals. Horizontal RMSE combines the east and north errors.}
\label{tab:stair-datum}
\small
\setlength{\tabcolsep}{5pt}
\begin{tabular}{@{}*{7}{l}@{}}
\toprule
 & \multicolumn{3}{l}{Before 840\,s} & \multicolumn{3}{l}{After 862\,s}\\
\cmidrule(lr){2-4}\cmidrule(l){5-7}
Estimator & Horizontal & Vertical & 3D & Horizontal & Vertical & 3D\\
\midrule
FAST-LIVO2 & 0.069 & 0.138 & 0.155 & 30.248 & 100.815 & 105.255\\
WLR-LIVO & 0.071 & 0.129 & 0.147 & 6.307 & 22.920 & 23.772\\
\bottomrule
\end{tabular}
\end{table}

\subsection{Short-term trajectory error across repeated impacts}

\begin{figure}[pos=tbp]
\centering
\includegraphics[width=\linewidth]{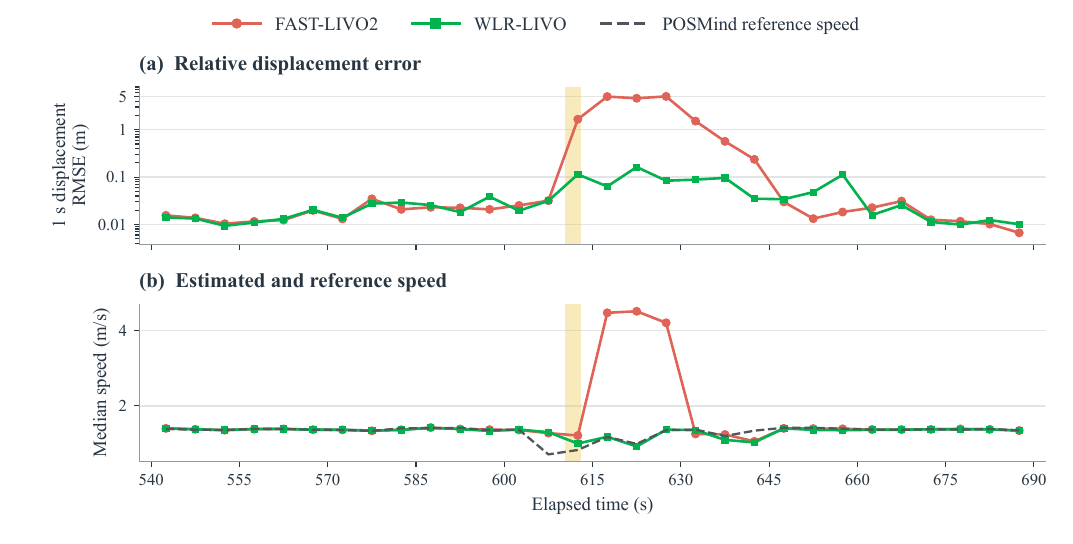}
\caption{Motion estimates through seven impacts on Square 02 (shaded interval). (a) RMSE of the one-second relative displacements in their starting body frames. (b) Median estimated and reference speed. Points are plotted at the midpoint of each five-second window.}
\label{fig:impact}
\end{figure}

On Square 02, seven impacts occur over 2.87\,s as the robot descends 0.79\,m and travels 2.89\,m horizontally. Mapping poses remain available throughout. In the first full five-second window after the last impact (615--620\,s), WLR-LIVO reduces the one-second relative displacement RMSE from 4.990 to 0.063\,m (Fig.~\ref{fig:impact}(a)). Its median speed is 1.178\,m/s, close to the POSMind estimate of 1.174\,m/s. FAST-LIVO2 estimates 4.482\,m/s (Fig.~\ref{fig:impact}(b)).

\subsubsection{Velocity increments during accelerometer clipping}

To measure the effect of impact compensation on the velocity increment, we select outdoor one-second intervals with an accelerometer reading of at least $3.99g$ in magnitude on any axis. Within each interval, we integrate the recorded and corrected specific force using the same gyro-derived orientation initialized from POSMind. The change between the two endpoint velocities from POSMind provides the reference increment.

Across 620 outdoor intervals, the 3D velocity-increment RMSE falls from 0.960 to 0.723\,m/s, a 24.7\% reduction, with improvements on 12 of 13 routes (Table~\ref{tab:increment-axis}). The pooled reduction is larger vertically, from 0.760 to 0.567\,m/s, than horizontally, from 0.586 to 0.449\,m/s.

\begin{table}[pos=tbp]
\centering
\caption{Velocity-increment RMSE (m/s) over one-second outdoor intervals with near-limit accelerometer readings. The last row pools all intervals.}
\label{tab:increment-axis}
\small
\setlength{\tabcolsep}{5pt}
\begin{tabular}{@{}ll*{6}{l}@{}}
\toprule
 & & \multicolumn{3}{l}{Recorded acceleration} & \multicolumn{3}{l}{Wheel-supported correction}\\
\cmidrule(lr){3-5}\cmidrule(l){6-8}
Route & Intervals & Horizontal & Vertical & 3D & Horizontal & Vertical & 3D\\
\midrule
Basketball Court & 35 & 0.265 & 0.250 & 0.364 & 0.258 & 0.246 & 0.357 \\
Grassland & 14 & 0.212 & 0.124 & 0.245 & 0.212 & 0.123 & 0.245 \\
Jungle & 134 & 0.476 & 0.641 & 0.799 & 0.359 & 0.438 & 0.566 \\
Lake & 23 & 0.365 & 0.477 & 0.600 & 0.364 & 0.476 & 0.599 \\
Mountain 01 & 118 & 1.069 & 1.439 & 1.793 & 0.784 & 1.060 & 1.318 \\
Mountain 02 & 111 & 0.323 & 0.280 & 0.427 & 0.299 & 0.275 & 0.406 \\
Playground & 15 & 0.151 & 0.155 & 0.216 & 0.151 & 0.155 & 0.217 \\
Square 01 & 25 & 0.481 & 0.735 & 0.879 & 0.344 & 0.536 & 0.637 \\
Square 02 & 35 & 0.705 & 0.818 & 1.080 & 0.550 & 0.602 & 0.815 \\
Street 01 & 27 & 0.273 & 0.271 & 0.384 & 0.216 & 0.241 & 0.324 \\
Street 02 & 13 & 0.173 & 0.164 & 0.238 & 0.172 & 0.164 & 0.238 \\
Street 03 & 37 & 0.183 & 0.144 & 0.233 & 0.181 & 0.139 & 0.228 \\
Street 04 & 33 & 0.286 & 0.249 & 0.379 & 0.286 & 0.249 & 0.379 \\
\midrule
All intervals & 620 & 0.586 & 0.760 & 0.960 & 0.449 & 0.567 & 0.723 \\
\bottomrule
\end{tabular}
\end{table}

\begin{figure}[pos=tbp]
\centering
\includegraphics[width=0.82\linewidth]{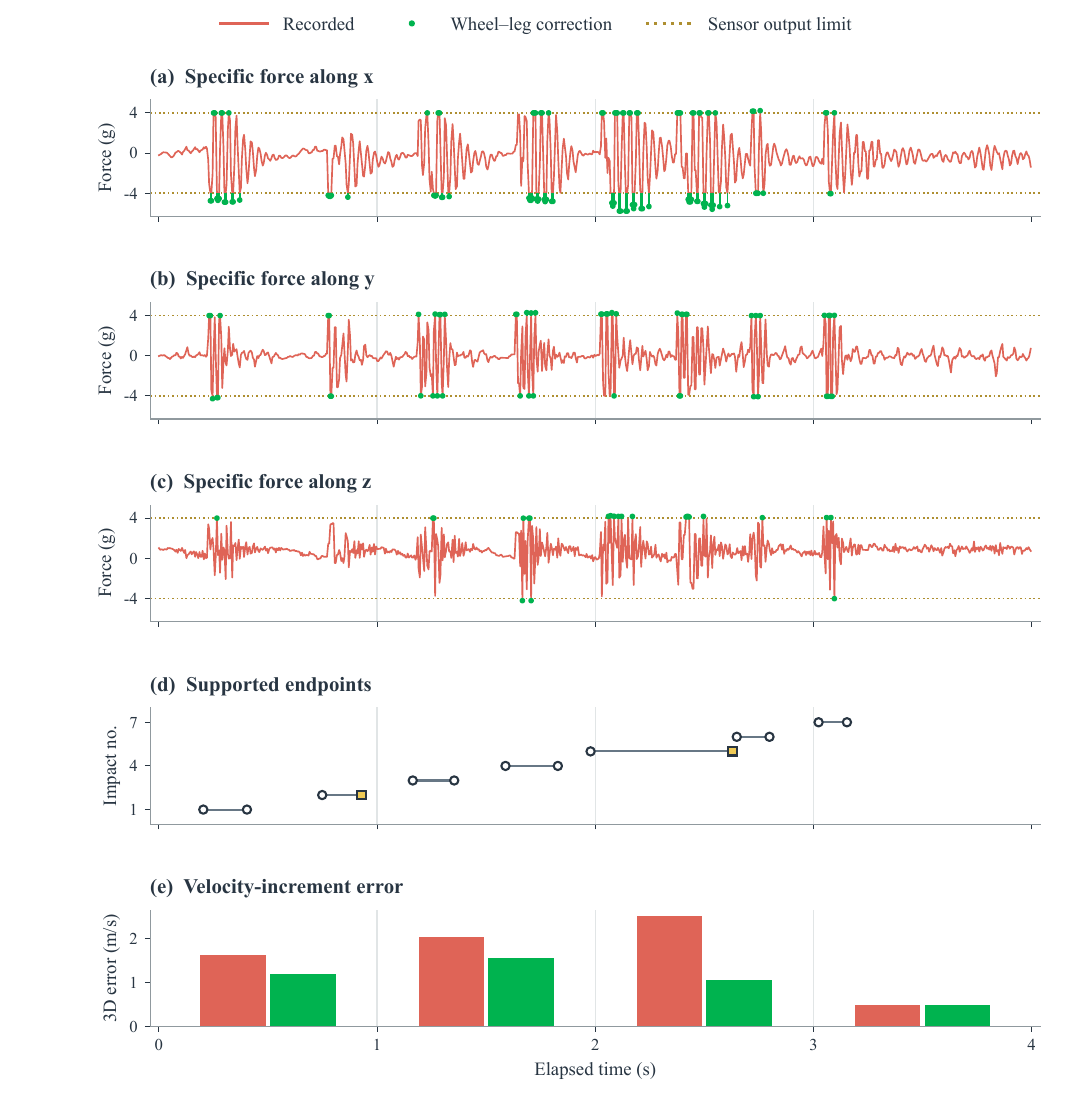}
\caption{Wheel-supported impact compensation on Square 02. (a--c) Recorded specific force, corrected samples and sensor limits on the three IMU axes. (d) Supported endpoints for each impact, using two wheels (circles) or four (squares). (e) Magnitude of the 3D velocity-increment error against POSMind over each of four one-second intervals.}
\label{fig:clipped-increments}
\end{figure}

Figure~\ref{fig:clipped-increments} shows the correction across the seven Square 02 impacts. At the third impact, the front wheels supply the velocity before clipping (Fig.~\ref{fig:wheel-contact}(d)), and the rear wheels supply it once support returns. Across the four one-second intervals in Fig.~\ref{fig:clipped-increments}(e), impact compensation reduces the 3D velocity-increment RMSE from 1.822 to 1.141\,m/s.

\FloatBarrier

\subsection{Whole-route ablation of wheel--leg constraints}

We run four estimator configurations separately on the same 17 routes: FAST-LIVO2, FAST-LIVO2 with impact compensation, the previous configuration with rolling velocity, yaw-rate and rest observations, and the full WLR-LIVO with the stepping velocity bound. The configurations share the same input recordings and FAST-LIVO2 frontends. Each complete trajectory is compared with the same route's 200\,Hz POSMind reference at common timestamps, with a separate rigid alignment for each estimate. Table~\ref{tab:contact-ablation} reports the mean of the per-route ATEs for each group and the individual scores on Building 01 and Square 02.

\begin{table}[pos=htbp]
\centering
\caption{Whole-route ATE (m) for four cumulative wheel--leg configurations. Group columns give mean route ATE. Building 01 and Square 02 are shown individually.}
\label{tab:contact-ablation}
\small
\setlength{\tabcolsep}{3.8pt}
\begin{tabularx}{\linewidth}{@{}>{\RaggedRight\arraybackslash}X*{6}{l}@{}}
\toprule
Configuration & All 17 & \makecell[l]{Outdoor\\(13)} & \makecell[l]{Indoor\\(4)} & \makecell[l]{Other\\15$^{a}$} & \makecell[l]{Building\\01} & Square 02 \\
\midrule
FAST-LIVO2 baseline & 5.796 & 4.696 & 9.371 & 1.418 & 34.976 & 42.291 \\
Add impact compensation & 3.377 & 1.560 & 9.283 & 1.392 & 34.704 & 1.821 \\
Add rolling velocity, yaw-rate and rest observations & 3.442 & 1.592 & 9.456 & 1.427 & 35.357 & 1.762 \\
Add stepping velocity bound (WLR-LIVO) & 1.651 & 1.369 & 2.567 & 1.233 & 7.849 & 1.730 \\
\bottomrule
\end{tabularx}
\par\smallskip\footnotesize $^{a}$All routes except Building 01 and Square 02.
\end{table}

On Square 02, impact compensation reduces ATE from 42.291 to 1.821\,m. The rolling velocity, yaw-rate and rest observations further reduce it to 1.762\,m, and the full method reaches 1.730\,m. On Building 01, adding the stepping velocity bound reduces ATE from 35.357 to 7.849\,m. The full configuration achieves the lowest mean ATE over all 17 routes, 1.651\,m.

On Building 01, the directional stepping bound also improves on a variant that bounds only the speed. It reduces ATE from 8.815 to 7.849\,m, showing the benefit of incorporating the direction of the supported velocity on this multilevel route.

\section{Discussion}
\subsection{Wheel and leg observations in mobile mapping}
The wheel and leg measurements improve the motion estimate at two timescales. On Square 02, the wheel-supported velocity increment reduces the displacement error following touchdown (Fig.~\ref{fig:impact}). On Building 01, the stepping bound limits vertical drift during stair descent and improves height estimates on successive landings (Fig.~\ref{fig:stair-sequence}). These results show how wheel--ground contact can improve the placement of measurements across locomotion transitions.

Wheel rotation, leg motion and motor effort play different roles in that constraint. Leg kinematics relate hub motion to the chassis, motor effort identifies loaded candidates, and agreement between wheel-derived velocities selects contacts that imply consistent chassis motion. The same supported velocity provides different constraints as the robot changes how it moves. This allows the estimator to use the motor measurements across rolling, stepping and touchdown.

\subsection{Evaluating complete surveys}
SmartPNT-WLR supports complementary tests of positioning and mapping. Outdoors, raw rover and base observations and the HG4930 measurements let researchers repeat GNSS/SINS processing and vary the handling of satellite observations. Indoors, the paired robot LiDAR streams and separate RS30 surveys support scan registration and map comparisons. The multilevel routes also allow evaluation of the height assigned to a landing or floor, a quantity relevant to placing inspection observations in a common map.

\section{Conclusions}
SmartPNT-WLR records wheel and leg telemetry alongside laser scans, imagery, inertial measurements and raw rover and base-station GNSS observations over 17 mixed-terrain surveys. The dataset supports studies of level-ground rolling, stepping and navigation under limited satellite visibility on the same platform. WLR-LIVO derives the velocity of the MID-360 IMU from loaded wheel contacts and uses the evidence according to the motion that generated it. Against the 200\,Hz POSMind reference, WLR-LIVO reduced route-mean aligned position RMSE by 71.5\% relative to FAST-LIVO2. The largest gains occurred on Square 02, where impacts distorted the estimated displacement, and Building 01, where stair descent produced substantial vertical drift. Even after excluding both routes, WLR-LIVO retained a 13.1\% reduction in mean ATE over the remaining 15.

\section*{Data and code availability}
The SmartPNT-WLR public dataset, WLR-LIVO source code and demonstration videos are available from the project website at \url{https://yanyanlai.github.io/WLR-LIVO}.

\section*{CRediT authorship contribution statement}
\textbf{Yanlai Yan} collected the field measurements and organized the sensor recordings and reference trajectories into SmartPNT-WLR (Investigation, Data curation). Yan also designed the wheel--leg constraints in WLR-LIVO, evaluated trajectory accuracy across the 17 routes, analysed the contribution of the individual constraints, and wrote the original manuscript (Methodology, Formal analysis, Writing -- original draft).
\textbf{Feng Zhu} provided the experimental equipment, secured funding and supervised the study, including advising on revisions to the manuscript (Supervision, Resources, Funding acquisition).
\textbf{Jiarui Lv} contributed to the design of the wheel--leg odometry method and reviewed, corrected and revised the manuscript (Methodology, Writing -- review \& editing).
\textbf{Haitao Yu}, \textbf{Zhichao Tian} and \textbf{Kaihong Chen} worked with Yanlai Yan on the field surveys to collect the multisensor recordings of the wheel-legged robot traversing indoor and outdoor environments (Investigation).
\textbf{Xiaohong Zhang} supervised the research, provided resources for the study and secured funding (Supervision, Resources, Funding acquisition).

\section*{Declaration of competing interest}
The authors declare that they have no known financial interests or personal relationships that could have influenced the work reported in this article.

\section*{Acknowledgments}
This research was supported by the National Science Fund for Distinguished Young Scholars of China (Grant No.~42425003) and by the National Natural Science Foundation of China (Grant Nos.~42374031 and 42388102).

\section*{Declaration of generative AI and AI-assisted technologies in the manuscript preparation process}
During manuscript preparation, the authors used OpenAI Codex to organize source material, assist with English drafting and check consistency among the text, tables and reported experimental results. The authors take full responsibility for the content of the article.

\bibliographystyle{cas-model2-names}
\bibliography{references,mobility,datasets-extra,hardware-extra}
\end{document}